\documentclass[10pt,twocolumn,letterpaper,pagebackref,breaklinks,colorlinks,allcolors=wacvblue]{article}

\usepackage{wacv}              

\usepackage{natbib}
\usepackage{bm}
\usepackage{graphicx}
\usepackage{booktabs}
\usepackage{multirow}
\usepackage[accsupp]{axessibility}  
\usepackage{amsmath}
\usepackage{algorithm}
\usepackage{algpseudocode}

\usepackage[most]{tcolorbox}
\newcommand\blfootnote[1]{%
  \begingroup
  \renewcommand\thefootnote{}\footnote{#1}%
  \addtocounter{footnote}{-1}%
  \endgroup
}

\usepackage[table]{xcolor}
\usepackage{orcidlink}
\usepackage{caption}

\definecolor{Gray}{RGB}{255, 200, 220}

\definecolor{wacvblue}{rgb}{0.21,0.49,0.74}

\def\wacvPaperID{1736} 
\def\confName{WACV}
\def\confYear{2027}

\title{Intent Makes the Difference: Intention Diffusion for Action Anticipation}

\author{%
  Seulgi Kim, Mohit Prabhushankar, Ghassan AlRegib \\
  Georgia Institute of Technology, Atlanta, GA, USA \\
  \texttt{\{seulgi.kim, mohit.p, alregib\}@gatech.edu} \\
}

\begin{document}
\twocolumn[{%

{ \large
\begin{itemize}[leftmargin=2.5cm, align=parleft, labelsep=2cm, itemsep=4ex,]

\item[\textbf{Citation}]{S. Kim, M. Prabhushankar, G. AlRegib, ``Intent Makes the Difference: Intention Diffusion for Action Anticipation," in \textit{2027 IEEE/CVF Winter Conference on Applications of Computer Vision (WACV), Orlando, Florida, USA, 2027.}}

\item[\textbf{Review}]{Date of Acceptance: Oct. 14th 2026}

\item[\textbf{Codes}]{\url{https://github.com/olivesgatech/IntenDiff}}

\item[\textbf{Bib}]  {@inproceedings\{kim2027intent,\\
    title=\{Intent Makes the Difference: Intention Diffusion for Action Anticipation\},\\
    author=\{Kim, Seulgi and Prabhushankar, Mohit and AlRegib, Ghassan\},\\
    booktitle=\{IEEE/CVF Winter Conference on Applications of Computer Vision\},\\
    year=\{2027\}\}}


\item[\textbf{Contact}]{
\{seulgi.kim, mohit.p, alregib\}@gatech.edu\\\url{https://alregib.ece.gatech.edu}\\}

\item[\textbf{Main\\contact}]{
alregib@gatech.edu}
\end{itemize}

}}]
\newpage
\linespread{0.97}
\twocolumn[{
\maketitle
\begin{figure}[H]
\hsize=\textwidth
\centering
\vspace{-0.2cm}
\includegraphics[width=\textwidth]{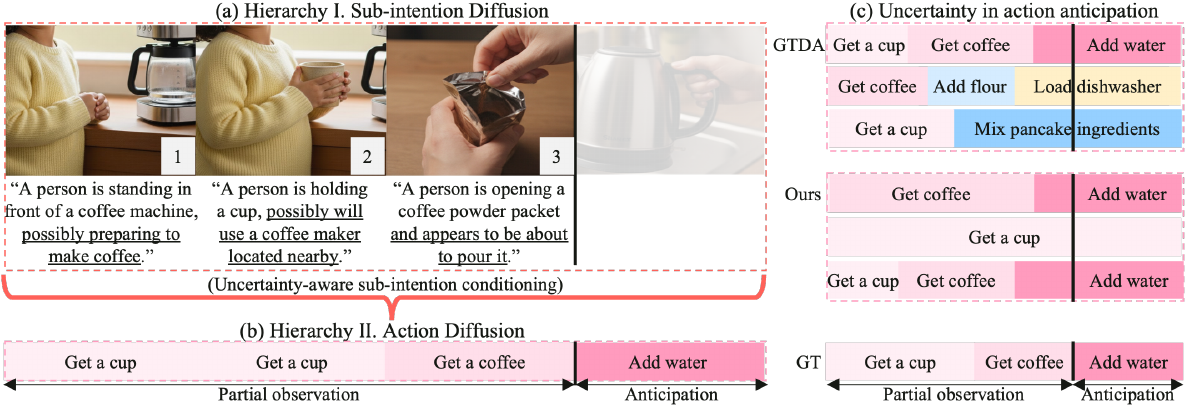}
\caption{\textbf{Overview of \textsc{IntenDiff}}. (a) Given a partially observed video, the model infers a sequence of temporally evolving sub-intentions. The underlined phrases in the text below each frame (\eg ``possibly preparing to make coffee'',  ``appears to be about to pour it'') denote the predicted sub-intention beyond what is directly visible in the frames. (b) Action Diffusion generates future actions using the sampled sub-intentions via uncertainty-aware conditioning. The resulting action sample lies under the same overall intention of the video (i.e. \textcolor{magenta}{``making coffee''}), as denoted by the pink color coding. (c) Each row corresponds to one generated action sample. Prior approaches that do not account for intention-level uncertainty can generate samples that drift away from the video's overall intention (pink), generating actions associated with different intention categories such as \textcolor{blue}{``making a pancake''} (blue) or \textcolor{olive}{``clean dishes''} (yellow). In contrast, \textsc{IntenDiff} generates action samples that remain aligned with the overall intention. Each phrase in (a) is decoded from the aligned sub-intention representation through the fine-tuned VLM generation head for visualization only.}
\vspace{-0.3cm}
\label{fig:figure1}
\end{figure}}]

\maketitle

\begin{abstract}
Action anticipation predicts future actions from partially observed videos. Because observations are limited, it requires inferring hidden intentions, leading to two uncertainties: (1) \textit{observation-level uncertainty} from partial or noisy visual evidence, and (2) \textit{intention-level uncertainty} because the same observation can imply multiple plausible future intentions. Prior work largely models only observation-level uncertainty, limiting long-horizon anticipation where unobserved, evolving intentions drive behavior.
We introduce \textsc{IntenDiff}, a hierarchical diffusion framework that explicitly models intention-level uncertainty via \textbf{sub-intentions}: temporally evolving short-term intentions that bridge the video’s \textit{global intention} and future actions. (1) Sub-Intention Diffusion starts from the global intention and stochastically samples sub-intention embeddings over time in a label-free manner. We ground these embeddings in language by co-fine-tuning with a vision--language model (VLM) using a contrastive alignment loss, producing multiple, linguistically coherent hypotheses beyond the visible frames. (2) Action Diffusion generates actions conditioned on sampled sub-intentions via uncertainty-aware conditioning, adaptively assigning higher weight to time segments where sub-intentions remain aligned with the global intention. By jointly capturing intention-level and observation-level uncertainty, \textsc{IntenDiff} yields intention-consistent and robust long-horizon predictions under partial observability. Empirically, \textsc{IntenDiff} achieves consistent gains across six benchmarks, advancing the state-of-the-art.
\blfootnote{This work is supported by the ML4Seismic Consortium at Georgia Tech.}
\end{abstract}

\vspace{-0.3cm}
\section{Introduction}
Action anticipation is the task of predicting future action sequences from partially observed videos~\citep{nawhal2022rethinking,abu2018will,abu2021long,sener2020temporal,gong2024actfusion,kim2025multi, wasim2025mixant, zatsarynna2025manta}. Unlike other video understanding tasks such as action recognition~\citep{li2024hierarchical,guo2022uncertainty,zhai2023soar, ma2019ts, kokilepersaud2023focal} or video summarization~\citep{huang2024multi, huang2024personalized}, which operate on actions already visible in the observed frames, action anticipation requires reasoning about future events. Anticipation involves inferring hidden intentions that are not directly observable, leading to two forms of uncertainty. First, observation-level uncertainty denotes ambiguity arising solely from partial or noisy visual cues in the observed frames. Intention-level uncertainty, on the other hand, refers to the ambiguity that occurs when the same observation may correspond to multiple plausible future intentions. These uncertainties are further amplified in long-horizon settings, where accurate action anticipation depends on evolving future intentions that cannot be inferred from the current visual evidence alone.

\vspace{-0.1cm}
Recent works have proposed various methods to address these challenges. Broadly, they fall into two categories: (i) stochastic methods and (ii) deterministic methods. First, stochastic approaches~\citep{abu2019uncertainty, zatsarynna2024gated,gong2024actfusion, wasim2025mixant, zatsarynna2025manta} model uncertainty by sampling multiple plausible trajectories through diffusion models. While they~\citep{abu2019uncertainty, zatsarynna2024gated,gong2024actfusion, wasim2025mixant, zatsarynna2025manta} effectively generate diverse outcomes, their uncertainty modeling is confined to the observation-level, and fails to semantically constrain samples within a coherent intention. For example, as shown in Figure~\ref{fig:figure1}(c), the generated action samples can drift from the video's overall intention (\textcolor{magenta}{``making coffee''} (pink)) toward entirely unrelated activities such as \textcolor{blue}{``making a pancake''} (blue) or \textcolor{olive}{``cleaning dishes''} (yellow)~\citep{huang2026novel}. We term such an overall intention of a video as \textit{global intention} $G$. Ideally, all samples should reside within an intention-consistent semantic space $\mathcal{S}_G$ associated with $G$, so that diversity reflects intention-consistent variation within \textcolor{magenta}{``making coffee''}. Second, deterministic methods~\citep{roy2022action,zhao2023antgpt, zatsarynna2023action, chu2025intention} explicitly incorporate the global intention $G$, recently via large language models (LLMs)~\citep{zhao2023antgpt, chu2025intention}. However, they face two limitations. First, they infer a single global intention from the observed actions~\citep{zhao2023antgpt, chu2025intention} as if the observations were certain. In other words, observation-level uncertainty is not represented despite under partial observations. Second, they treat the global intention $G$ as static over time~\citep{zhao2023antgpt, chu2025intention}, even though in practice intentions are inherently dynamic. A global intention typically unfolds into a sequence of evolving sub-intentions as new observations arrive. Consider frames 1-3 in Figure~\ref{fig:figure1}. In frame 1, a person may first form sub-intentions such as boiling water first and then pouring coffee grounds. However, as the third frame arrives, sub-intention is updated to \emph{`be about to pour coffee grounds'}, different from the sub-intention in frame 1 and 2. Ignoring this temporal evolution and decomposition of intention prevents the model from capturing the hidden, fine-grained intentions required for long-horizon action anticipation.

In this work, we present \textsc{IntenDiff}, a hierarchical diffusion framework that jointly addresses intention-level and observation-level uncertainty by modeling uncertainty explicitly in the intention space. It comprises two coupled levels of diffusion. First, starting from a language-grounded global intention $G$, a \textit{sub-intention diffusion} module stochastically samples sub-intention embeddings over time, without requiring human annotation. We define \textbf{\textit{intention-level uncertainty}} as the dispersion of the sampled sub-intentions within $\mathcal{S}_G$. To ensure that this dispersion reflects intention-consistent variation within $\mathcal{S}_G$, we co-fine-tune the \textit{sub-intention diffusion} module with a vision language model (VLM) via a contrastive alignment loss, and align each sub-intention with the language-grounded global intention $G$. We show in Sec.~\ref{lab:prob-definition} that the dispersion of the resulting aligned samples reduces to the \textbf{\textit{intention-level uncertainty}}. Second, an \textit{action diffusion} module generates actions conditioned on the sampled sub-intentions via uncertainty-aware conditioning. Concretely, time segments where the sampled sub-intentions drift outside $S_G$ receive lower attention weight. In effect, action diffusion yields intention-consistent, robust long-horizon action anticipation.

Our contributions are as follows:
\begin{enumerate}
    \item We introduce \textsc{IntenDiff}, a framework that (i) samples language-grounded sub-intentions in a label-free manner, and (ii) generates future actions with uncertainty-aware conditioning.
    \item We define intention-level uncertainty as the dispersion of sampled sub-intentions within $\mathcal{S}_G$, and show that aligning diffusion samples with VLM anchors reduces to a concrete realization of this uncertainty. This is different from previous works that treat uncertainty as dispersion over observation-level trajectories.
    
    \item \textsc{IntenDiff} achieves consistent gains across six benchmarks, advancing the state-of-the-art in action anticipation.    
\end{enumerate}
\vspace{-0.2cm}
\vspace{-0.2cm}
\section{Related Work}
\vspace{-0.2cm}
\noindent We present more detailed related works in Appendix Section~\ref{lab:more-related-works}.
The availability of large-scale video datasets~\citep{kokilepersaud2023focal, kaviani2025hierarchical,damen2022rescaling,grauman2022ego4d,kuehne2014language,li2018eye} has spurred progress in action anticipation~\citep{zhong2023survey}. Short-horizon action anticipation predicts the next single action within a few seconds~\citep{fernando2021anticipating,furnari2019would,sener2020temporal}, whereas long-horizon action anticipation predicts an extended sequence of future actions far into long-range video~\citep{abu2018will,abu2021long,sener2020temporal,gong2024actfusion}, posing a distinctly forward-looking challenge~\citep{nawhal2022rethinking}. Approaches for long-horizon action anticipation can be grouped into (i) deterministic, and (ii) stochastic methods.

\vspace{0.1cm}
\noindent \textbf{Deterministic approaches} are favored for clear prediction and computational efficiency. Early approaches integrate CNNs with RNNs to capture temporal dependencies~\citep{abu2018will}. Later,~\citep{gong2022future, zhong2023anticipative, kim2025multi, kim2025countering} replace RNNs with Transformers to better handle long-range context. Building on this, recent studies~\citep{roy2022action,zhao2023antgpt, zatsarynna2023action, chu2025intention} leverage global intentions to stabilize long-horizon predictions. ~\citep{roy2022action, zatsarynna2023action} propose global intention-action co-training with ground truth global intention labels. ~\citep{zhao2023antgpt, chu2025intention} generate global intentions with large language models (LLMs) and condition predictors on them. Although global intention conditioning improves robustness, these approaches amplify error propagation on limited observation windows, because they infer a single global intention from partial, noisy observations and then treat it as ground truth, which can lead to early misclassification. To reduce overconfidence and curb long-horizon error propagation, we generate probabilistic sub-intentions that evolve over time and use them to condition an action diffusion model with an attention module, modeling and regularizing observation-level uncertainty.

\vspace{0.1cm}
\noindent \textbf{Stochastic approaches} address long-horizon action anticipation by explicitly modeling action-level uncertainty, generating multiple plausible futures~\citep{furnari2018leveraging,abu2019uncertainty,suris2021learning,guo2024uncertainty}. Classical stochastic approaches rely on probabilistic sequence models. Recently, diffusion models are being explored to capture different possible future actions by iteratively sampling them from Gaussian noise~\citep{abu2019uncertainty,tanke2023social,zatsarynna2024gated,gong2024actfusion}. Notably, ~\citep{zatsarynna2024gated, gong2024actfusion} propose a unified diffusion model capable of addressing both temporal action segmentation and long-term action anticipation within a single architecture. However, these methods treat uncertainty primarily at the observation-level while leaving the intention-level ambiguity underexplored. In this work, we present probabilistic sub-intentions to provide an intention-level uncertainty signal that complements observation-level uncertainty.

\vspace{-0.3cm}
\begin{figure}[t]
\centering
\includegraphics[width=\linewidth]{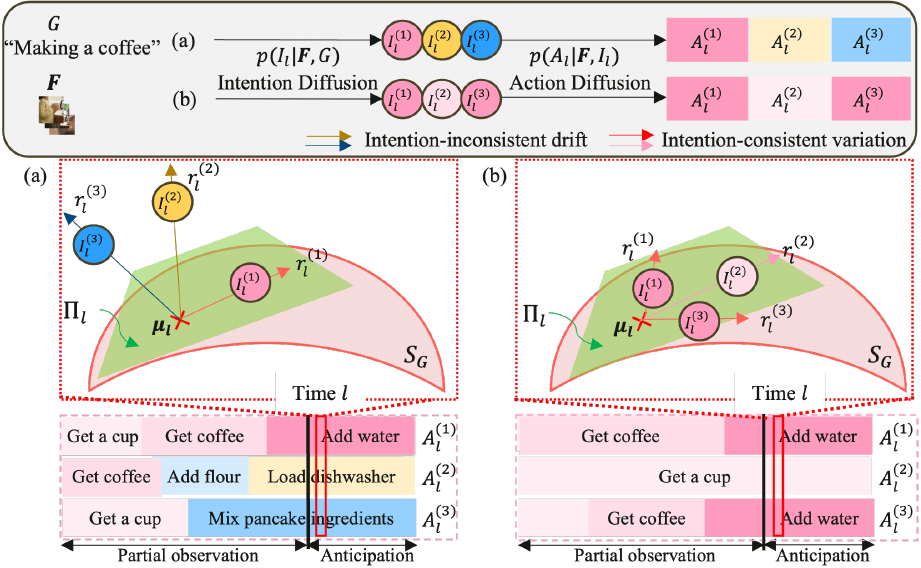}
\vspace{-0.4cm}
   \caption{This illustrates the problem formulation described in Section~\ref{lab:prob-definition}. At time $\ell$, we define $\mathcal{S}_G$ as the intention-consistent semantic space anchored at $\mu_\ell$, where intention-consistent sub-intention samples are expected to lie. Given stochastic sub-intention samples $\{I_\ell^{(s)}\}_{s=1}^S$, we form residuals $r_\ell^{(s)} = I_\ell^{(s)}-\mu_\ell$ and quantify intention-level uncertainty $\mathcal{U}_\ell$ as the sample dispersion with respect to $\mathcal{S}_G$. (a) shows intention-inconsistent drift case, where $r_\ell^{(s)}$ drift outside $S_G$ at time $\ell$. (b) In contrast, our method promotes intention-consistent variation by keeping samples anchored around $\mu_\ell$ and varying primarily within $\mathcal{S}_G$, resulting in more coherent and intention-consistent anticipation.}
\vspace{-0.3cm}
\label{fig:figure2}
\end{figure}
\begin{figure}[t]
\centering
\includegraphics[width=\linewidth]{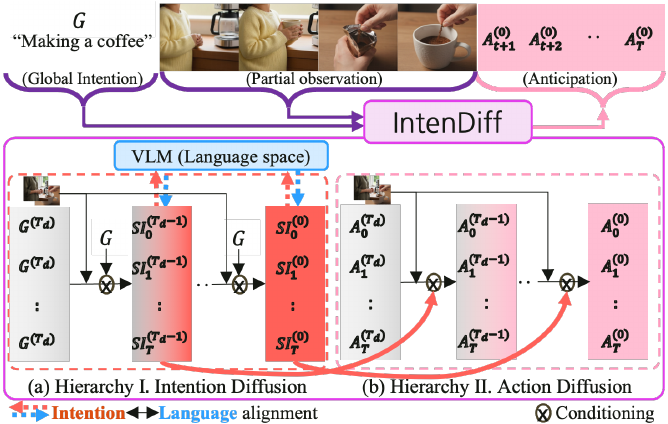}
   \caption{\textsc{IntenDiff} consists of two diffusion stages. (a) (Section~\ref{sec:3.2}) Intention Diffusion starts from a \textcolor{gray}{noisy global intention} (gray), and stochastically samples a sequence of \textcolor{red}{sub-intentions $I_{0:T}^{(\tau)}$} (red) over diffusion timesteps $\tau$, conditioned on the global intention $G$. (b) (Section~\ref{sec:3.3}) Action Diffusion generates future \textcolor{magenta}{actions $A_{t+1:T}^{(\tau)}$} (pink) conditioned on the sampled sub-intentions through uncertainty-aware conditioning, denoted by red arrows.}
\vspace{-0.5cm}
\label{fig:flowchart}
\end{figure}
\vspace{-0.2cm}
\section{Methodology}
\label{lab:methodology}
\vspace{-0.1cm}
\subsection{Problem Formulation}
\label{lab:prob-definition}
\noindent \textbf{\textit{Notation.}}
We denote a partially observed video as $\bm{F}=\{F_0,\dots,F_t\}$ and the future action sequence as $A_{t+1:T}=\{A_{t+1},\dots,A_T\}$. The global intention of $\bm{F}$ is a high-level text prompt $G$ (\eg, ``making coffee''), which we embed using a CLIP text encoder~\citep{radford2021learning}. Unless otherwise specified, we use $G$ to denote this CLIP-embedded vector throughout this section. We show the ablations for different text encoders in Table~\ref{tab:clip}. To serve as an intermediate latent representation between $G$ and future actions $A_{t+1:T}$, we introduce a temporally evolving latent sub-intention sequence $I_{0:T}=\{I_0,\dots,I_T\}$, where $I_\ell$ represents a short-term intention at video time $\ell$.

\vspace{0.1cm}
\noindent \textbf{Problem statement.} Given inputs $\bm{F}$ and $G$, our goal is to predict future actions $A_{t+1:T}$. This is described in the upper part of Figure~\ref{fig:flowchart}.
Formally, we aim to model the conditional distribution $p(A_{t+1:T}\mid \bm{F},G)$. Then,
\begin{equation}
p(A_{t+1:T}\mid \bm{F},G)
=
\int
p\!\left(A_{t+1:T}\mid \bm{F},\, I_{0:T}\right)\,
p(I_{0:T}\mid \bm{F},G)\, dI_{0:T},
\label{eq:factor_with_utan}
\end{equation}
where we decompose the action anticipation problem into sampling plausible sub-intentions (Section~\ref{sec:3.2}, Intention Diffusion: $p(I_{0:T}\mid \bm{F},G)$) and predicting actions conditioned on them (Section~\ref{sec:3.3}, Action Diffusion: $p\!\left(A_{t+1:T}\mid \bm{F},\, I_{0:T}\right)$).


\vspace{0.1cm}
\noindent \textbf{\textit{Definition 1. Intention-consistent semantic space $\mathcal{S}_G$.}} Motivated by the geometric view that generative models can be analyzed via a structured manifold learned from data~\citep{saito2025tangential, kokilepersaud2025hex, kim2026geopid}, we define $\mathcal{S}_G \subset \mathbb{R}^D$~\citep{huang2022riemannian} as the intention-consistent semantic space associated with $\bm{F}$ and $G$, the region in which intention-consistent sub-intention representations are expected to lie. This space is not directly observable. We therefore realize it operationally through the VLM alignment loss $\mathcal{L}_{\text{vlm}}$, (Sec.~\ref{sec:3.2}): by pulling diffusion samples toward the VLM anchors, the loss yields aligned representations whose span serves as our working approximation of $\mathcal{S}_G$.

\vspace{0.1cm}
\noindent \textbf{\textit{Definition 2. Intention-level Uncertainty.}}
At each video time $\ell$, given $S$ stochastic sub-intention samples $\{I_\ell^{(s)}\}_{s=1}^S$ and a semantic anchor $\mu_\ell$, we define residuals $r_\ell^{(s)} = I_\ell^{(s)}-\mu_\ell$. We define intention-level uncertainty as the diversity of sub-intention samples restricted to the semantic space $\mathcal{S}_G$. Following~\citep{zhang2013probabilistic, jacobsen2025staying, saito2025tangential} that decomposes variations into tangential and normal components via a local tangent space approximation~\citep{huang2022riemannian}, we estimate an $m$-dimensional tangent subspace basis $\Pi_\ell\in\mathbb{R}^{D\times m}$ from $\{r_\ell^{(s)}\}_{s=1}^S$ through SVD, and isolate the tangential component of each residual by projecting it onto $\Pi_\ell$, yielding $r_{\ell,\parallel}^{(s)} \;=\; \Pi_\ell \Pi_\ell^\top r_\ell^{(s)}$.
Thus, we formulate \textit{intention-level uncertainty} as
\begin{equation}
\mathcal{U}_\ell
= \mathbb{E}_{s}\!\left[\left\| r_{\ell,\parallel}^{(s)} \right\|_2^2\right]
=
\mathbb{E}_{s}\!\left[\left\| \Pi_\ell \Pi_\ell^\top r_\ell^{(s)} \right\|_2^2\right],
\label{eq:uncertainty}
\end{equation}
where $\mathbb{E}_s[\cdot]$ denotes the average over $S$ samples. This captures the spread of plausible sub-intentions at time $\ell$ along $\mathcal{S}_G$. Our goal in this paper is to encourage the sampled distribution to reflect intention-consistent variation within $\mathcal{S}_G$ (Section~\ref{sec:3.2}) while down-weighting intention-inconsistent drift outside $\mathcal{S}_G$ (Section~\ref{sec:3.3}).


\subsection{Intention Diffusion}
\label{sec:3.2}

\noindent \textbf{Overview.} In this section, our goal is to specify how we model the sub-intention distribution $p(I_{0:T}\mid \bm{F},G)$ in Eq.~\eqref{eq:factor_with_utan}. This is described in Figure~\ref{fig:flowchart} (a). By sampling multiple trajectories $\{I_{0:T}^{(s)}\}_{s=1}^S$ from this distribution, we obtain the stochastic sub-intentions needed to quantify the \textbf{\textit{intention-level uncertainty}} $\mathcal{U}_{0:T}$ defined in \textbf{\textit{Definition 2}}.

\vspace{0.1cm}
\noindent
\textbf{Diffusion formulation.} We model each sub-intention sequence $I_{0:T}$ across diffusion steps $\tau=0,\dots,T_d$,
denoted $I_{0:T}^{(\tau)}$, where $I_{0:T}^{(0)}$ is the clean sub-intention sequence and $I_{0:T}^{(T_d)}\sim\mathcal{N}(0,\mathbf{I})$ is the fully noised prior. Since sub-intentions are not annotated, the forward process starts from the clean representation of the global intention $G$, which is progressively perturbed with Gaussian noise to yield noisy sub-intention latents $I_{0:T}^{(T_d)}$.
The reverse process is modeled as the conditional Markov chain
$p_\theta(I_{0:T}^{(0:T_d)} \mid \bm{F}, G)
=
p(I_{0:T}^{(T_d)})
\prod_{\tau=1}^{T_d}
p_\theta\!\big(I_{0:T}^{(\tau-1)} \mid I_{0:T}^{(\tau)}, \bm{F}, G\big)$,
where $p(I_{0:T}^{(T_d)})=\mathcal{N}(0,\mathbf{I})$. Sampling this reverse chain yields multiple plausible sub-intention trajectories $\{I_{0:T}^{(0,s)}\}_{s=1}^S$, from which we estimate intention-level uncertainty via \textbf{\textit{Definition 2}}.

\vspace{0.1cm}
\noindent
\textbf{Global-intention conditioning.}
As depicted in Figure~\ref{fig:flowchart}(a), to ensure that sampled sub-intentions remain tied to the same global intention $G$ across time and diffusion steps, we inject $G$ at every reverse step.
Concretely, we condition the denoiser on $G$ by leveraging standard self-conditioning strategy~\citep{chen2022analog, zatsarynna2024gated} with a causal attention ($\mathrm{CATT}$)~\citep{ye2025yan, wang2023modelscope, guo2023animatediff}:
\vspace{-0.2cm}
\begin{equation}
\begin{split}
& p_\theta(I_{0:T}^{(0:T_d)} \mid \bm{F}, G) = p(I_{0:T}^{(T_d)}) \\
& \quad \times \prod_{\tau=1}^{T_d}
p_\theta\!\big(I_{0:T}^{(\tau-1)} \mid I_{0:T}^{(\tau)}, \bm{F}, \mathrm{CATT}(I_{0:T}^{(\tau)},G)\big).
\end{split}
\label{eq:int_changed_reverse_chain}
\end{equation}
We provide additional ablations for our conditioning mechanism in Appendix Section~\ref{supp:ablations}. To further encourage consistency with the global intention $G$, we regularize with a cosine alignment loss between each sub-intention and $G$:
\vspace{-0.2cm}
\begin{equation}
\mathcal{L}_{\text{global}} \;=\; 
\frac{1}{T}\sum_{\ell=0}^{T} \big(1-\cos(I_\ell^{(\tau)},G)\big).
\label{eq:l_global}
\end{equation}

\begin{table}[t!]
  \centering

  \begin{minipage}[t]{0.47\linewidth}
  \centering
  \renewcommand{\arraystretch}{1.2}
  \resizebox{\linewidth}{!}{
  \begin{tabular}{@{}lcc@{}}
  \toprule
  \textit{r} value & $\alpha=0.2$ & $\alpha=0.3$ \\
  \midrule
  DARai-\textit{coarse}~\citep{kaviani2025hierarchical} & 0.8676 & 0.8841  \\
  DARai-\textit{fine-grained}~\citep{kaviani2025hierarchical} & 0.8842 & 0.8847 \\
  \bottomrule
  \end{tabular}}
  \captionof{table}{This table shows the Pearson correlation coefficient between $\gamma$ and the intention-level uncertainty computed as
  $\mathcal{U}_\ell^m$ (Eq.~\ref{eq:dispersion_scaling}) on the DARai dataset~\citep{kaviani2025hierarchical}, across different label granularities
  and different video observation rates ($\alpha$).}
  \vspace{-0.2cm}
  \label{tab:alpha_perf}
  \end{minipage}
  \hfill
  \begin{minipage}[t]{0.47\linewidth}
  \centering
  \renewcommand{\arraystretch}{1.2}
  \resizebox{\linewidth}{!}{
  \begin{tabular}{@{}lcc@{}}
  \toprule
  \textit{r} value & $\alpha=0.2$ & $\alpha=0.3$ \\
  \midrule
  DARai-\textit{coarse}~\citep{kaviani2025hierarchical} & $-$0.60 & $-$0.64  \\
  DARai-\textit{fine-grained}~\citep{kaviani2025hierarchical}  & $-$0.70 & $-$0.60 \\
  NTURGBD~\citep{shahroudy2016ntu} & $-$0.33 & $-$0.27  \\
  UTKinects~\citep{xia2012view} & $-$0.32 & $-$0.24  \\
  \bottomrule
  \end{tabular}}
  \captionof{table}{This table shows the Pearson correlation coefficient between intention-inconsistent drift (Eq.~\ref{eq:intention_inconsistent})
  and the magnitude of uncertainty-aware causal attention weights, across different datasets and different video observation rates ($\alpha$).}
  \vspace{-0.2cm}
  \label{tab:correlation}
  \end{minipage}

  \vspace{-0.4cm}
  \end{table}
\begin{figure*}[t]
\centering
\includegraphics[width=\linewidth]{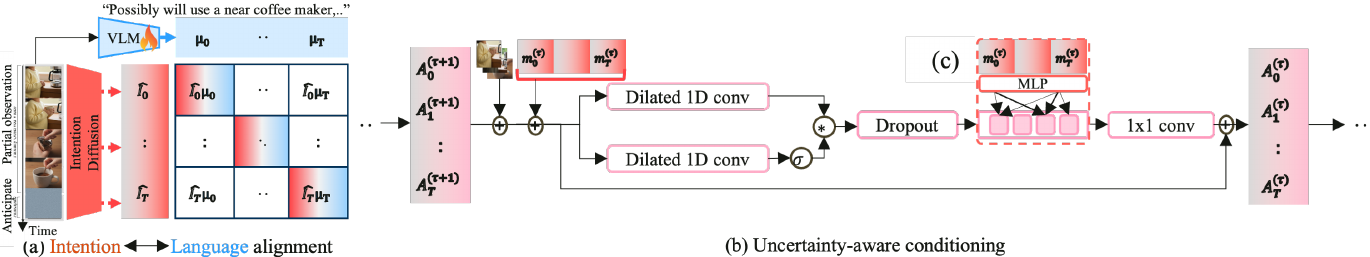}
\vspace{-0.5cm}
   \caption{(a) This figure shows how each sub-intention $I_\ell^{(\tau)}$ is aligned to the \textcolor{blue}{VLM latent space ($\mu_{0:T}$)} (blue) to obtain language-grounded semantics during Intention Diffusion. (b) This shows a sampled sub-intention vector $I^{(\tau)}_{0:T}$ conditioning in the action diffusion stage. At diffusion step $\tau$, the noisy action sequence $A^{(\tau+1)}_{0:T}$ is passed through a reverse denoiser $D_\phi$. (c) denotes uncertainty-aware conditioning, where the sampled $\{m_\ell^{(s)}\}_{s=1}^S$ from Intention Diffusion attends to the action features with a causal attention.}
\vspace{-0.5cm}
\label{fig:level2-arc}
\end{figure*}
\vspace{-0.2cm}
\noindent \textbf{VLM alignment.} 
This section is described in Figure~\ref{fig:level2-arc} (a). To endow sub-intention samples with explicit semantics and encourage them to remain within $\mathcal{S}_G$, we align sub-intention samples with VLM latent via a contrastive loss~\citep{chen2020simple, hjelm2018learning, khosla2020supervised, henaff2020data, tian2020contrastive}.
We jointly learn projection heads $g_I$ and $g_T$ so that the $\ell_2$-normalized projected representations define $\mathcal{S}_G$ (\textbf{\textit{Definition 1}}).
Specifically, for each time $\ell$, we define the normalized VLM anchor as $\mu_\ell \;:=\; \frac{g_T(T_\ell)}{\|g_T(T_\ell)\|}$ and the normalized sub-intention representation as $\hat{I}_\ell \;:=\; \frac{g_I(I_\ell^{(0)})}{\|g_I(I_\ell^{(0)})\|}$.
We then apply a contrastive alignment loss~\citep{chen2020simple, hjelm2018learning, khosla2020supervised, henaff2020data, tian2020contrastive} with temperature $\kappa>0$:
\vspace{-0.2cm}
\begin{equation}
\mathcal{L}_{\text{vlm}}
= -\frac{1}{T}\sum_{\ell=0}^{T}
\log
\frac{\exp\!\big(\cos(\hat{I}_\ell,\mu_\ell)/\kappa\big)}
{\sum_{u=0}^{T}\exp\!\big(\cos(\hat{I}_\ell,\mu_u)/\kappa\big)}.
\label{eq:l_vlm}
\end{equation}
\noindent \textbf{Realization of intention-level uncertainty.}
Let us sample $S$ denoised sub-intention trajectories $\{I_\ell^{(0,s)}\}_{s=1}^S$ at each time $\ell$ and map each sample to the same normalized space as $\mu_\ell \;:=\; \frac{g_T(T_\ell)}{\|g_T(T_\ell)\|}$, resulting $\hat{I}_\ell^{(s)} \;:=\; \frac{g_I(I_\ell^{(0,s)})}{\|g_I(I_\ell^{(0,s)})\|}$. We then construct conditioning tokens by interpolating between the anchor $\mu_\ell$ and each aligned diffusion sample $\hat{I}_\ell^{(s)}$:
\begin{equation}
m_\ell^{(s)} \;=\; \gamma\,\mu_\ell + (1-\gamma)\,\hat{I}_\ell^{(s)}, 
\qquad \gamma\in[0,1],
\label{eq:cond_token_m}
\end{equation}
where a learnable parameter $\gamma\in[0,1]$ sets the anchoring strength toward $\mu_\ell$, giving the residual as $m_\ell^{(s)} - \mu_\ell = (1-\gamma)(\hat{I}_\ell^{(s)} - \mu_\ell)$.
Plugging $(m_\ell^{(s)}-\mu_\ell)$ into Eq.~\eqref{eq:uncertainty}:
\begin{equation}
\mathcal{U}_\ell^m 
= \mathbb{E}_s\!\left[\left\| \Pi_\ell \Pi_\ell^\top (m_\ell^{(s)}-\mu_\ell) \right\|_2^2\right]
= (1-\gamma)^2\, \mathcal{U}_\ell.
\label{eq:dispersion_scaling}
\end{equation}
In other words, the variation of $\{m_\ell^{(s)}\}_{s=1}^S$ is a concrete realization of \textbf{\textit{intention-level uncertainty}}, and is used as a conditioning signal for Action Diffusion in Sec.~\ref{sec:3.3}.

In Table~\ref{tab:alpha_perf}, we further analyze how the learnable parameter $\gamma$ in Eq.~\eqref{eq:cond_token_m} changes with the realized intention-level uncertainty $\{\mathcal{U}_\ell^m\}_{\ell=0}^{T}$ over time.
Across all observation rates $\alpha$, we observe a consistently high correlation that $\gamma$ tends to increase when the sub-intention samples exhibit larger variation within $\mathcal{S}_G$. We posit that, as more sampled intentions remain on $\mathcal{S}_G$, increasing $\gamma$ strengthens the semantic anchoring toward $\mu_\ell$, thereby reinforcing the intention-consistent meaning of the conditioning tokens.

\vspace{0.1cm}
\noindent \textbf{Training Intention Diffusion.} Combining global-intention consistency (Eq.~\ref{eq:l_global}) and VLM alignment (Eq.~\ref{eq:l_vlm}), we optimize
\begin{equation}
\mathcal{L}_{\text{intent}}
=
\lambda_{\text{global}}\mathcal{L}_{\text{global}}
+
\lambda_{\text{vlm}}\mathcal{L}_{\text{vlm}}.
\label{eq:l_intent}
\end{equation}
This objective encourages the sampled distribution $p(I_{0:T}\mid \bm{F},G)$ to produce semantically grounded sub-intention trajectories whose dispersion reflects intention-level uncertainty within $\mathcal{S}_G$.

\subsection{Action Diffusion}
\label{sec:3.3}
\noindent \textbf{Overview.}
In this section, our goal is to model the conditional distribution of future actions given the partial observation $\bm{F}$ and the intention-level uncertainty signal obtained from Intention Diffusion. This is described in Figure~\ref{fig:flowchart} (b).

\vspace{0.1cm}
\noindent \textbf{Uncertainty-aware conditioning.}
By Eq.~\eqref{eq:cond_token_m}, Intention Diffusion yields $S$ conditioning tokens $\{m_\ell^{(s)}\}_{s=1}^S$ at time $\ell$, each encoding a plausible sub-intention grounded within $\mathcal{S}_G$. Figure~\ref{fig:level2-arc} (b) shows how these tokens are fed into Action Diffusion. Concretely, we first aggregate them into a single vector via an MLP, $\bar{m}_\ell = \text{MLP}\!\left(\{m_\ell^{(s)}\}_{s=1}^S\right)$, which then modulates Action Diffusion through a causal attention block.
Ideally, the $S$ sub-intention samples should spread along the surface of $\mathcal{S}_G$, so that $\bar{m}_\ell$ encodes an intention-consistent conditioning token.

To analyze how intention-inconsistent drift outside $\mathcal{S}_G$ is reflected in causal attention block in Figure~\ref{fig:level2-arc} (b), we isolate the normal component from the residual of each conditioning token $m_\ell^{(s)} - \mu_\ell = (1-\gamma)r_\ell^{(s)}$:
\begin{equation}
\begin{split}
(m_\ell^{(s)} - \mu_\ell)_{\perp}
&= (m_\ell^{(s)} - \mu_\ell) - \Pi_\ell \Pi_\ell^\top (m_\ell^{(s)} - \mu_\ell) \\
&= (1-\gamma)\left(r_\ell^{(s)} - \Pi_\ell \Pi_\ell^\top r_\ell^{(s)}\right).
\end{split}
\label{eq:intention_inconsistent}
\end{equation}
As defined in Section~\ref{lab:prob-definition}, intention-consistent samples are expected to lie on $\mathcal{S}_G$, which means that variation along its tangent directions reflects consistent diversity. The normal component $(m_\ell^{(s)} - \mu_\ell)_{\perp}$, by construction orthogonal to this tangent space, instead measures how far a token departs from $\mathcal{S}_G$~\citep{jacobsen2025staying}. We therefore use its magnitude as a quantitative signal of intention-inconsistent drift~\citep{wang2020understanding, wu2025pca++, saito2025tangential}. Table~\ref{tab:correlation} reports consistent negative Pearson correlations between the attention weights and $\mathbb{E}_s[\|(m_\ell^{(s)} - \mu_\ell)_{\perp}\|_2^2]$ across all datasets. This suggests that the uncertainty-aware conditioning module assigns higher attention to time steps where conditioning tokens remain within $\mathcal{S}_G$, and lower attention where tokens drift outside $\mathcal{S}_G$. Consequently, \textsc{IntenDiff} not only preserves semantically consistent diversity along the intention-consistent direction, but also down-weights intention-inconsistent drift.

\begin{table}[t!]
\caption{State-of-the-art comparisons of action anticipation performance across five benchmarks under varying conditions of $\alpha$ (observation rate) and $\beta$ (prediction rate). ``Determ" denotes deterministic method, ``Stochas" indicates stochastic method, and ``Stochas Top-1" denotes Top-1 MoC in stochastic method. ``R3D (RGB)" refers to the R3D model trained solely with RGB input, without depth modality. Bold represents the highest accuracy.}
\vspace{-0.2cm}
\centering
\scalebox{0.45}{
\renewcommand{\arraystretch}{1.2}
\begin{tabular}{@{}lllcccccccc@{}}
\toprule
\multirow{2}{*}{Dataset} & \multirow{2}{*}{Methods} & & \multicolumn{4}{c}{$\beta (\alpha=0.2)$} & \multicolumn{4}{c}{$\beta (\alpha=0.3)$} \\  
\cmidrule(lr){4-7} \cmidrule(lr){8-11} 
 & & & 0.1 & 0.2 & 0.3 & 0.5 & 0.1 & 0.2 & 0.3 & 0.5  \\  
\midrule
\multirow{9}{*}{\shortstack{DARai~\citep{kaviani2025hierarchical} \\ -\textit{fine-grained}}}
& Determ
& RNN \cite{abu2018will} & 7.45 & 5.69 & 4.66 & 3.58 & 9.07 & 7.35 & 6.40 & 5.04 \\  
& & CNN \cite{abu2018will} & 7.70 & 6.28 & 5.38 & 3.98 & 6.69 & 5.48 & 5.10 & 3.86 \\  
& & FUTR \cite{gong2022future} & 17.09 & 12.34 & 10.39 & 8.18 & 18.59 & 15.83 & 13.26 & 10.81 \\ 
& & AFFT \cite{zhong2023anticipative} & 14.13 & 13.38 & 13.49 & 9.53 & 17.01 & 17.26 & 15.18 & 10.91 \\
& & GTAN \cite{zatsarynna2024gated} & 25.66 & 24.06 & 22.60 & 22.05 & 26.30 & 25.43 & 22.40 & 18.88 \\
& & R3D (RGB)~\citep{kim2025countering} & 20.12 & 18.49 & 16.11 & 13.28 & 24.62 & 22.93 & 22.78 & 18.68 \\ 
& & R3D~\citep{kim2025countering} & 30.57 & 25.92 & 23.02 & 16.68 & 26.97 & 26.43 & 23.81 & 18.02 \\  
\cmidrule(lr){2-11}
& Stochas& GTD \cite{zatsarynna2024gated}& 18.13 & 15.18 & 16.55 & 14.62 & 15.14 & 15.76 & 12.98 & 14.12 \\
& & ActFusion \cite{gong2024actfusion}& 15.54 & 14.73 & 12.70 & 12.97 & 15.33 & 13.81 & 15.18 & 13.78 \\
& & \cellcolor{Gray}\textbf{IntenDiff (Ours)}& \cellcolor{Gray}\textbf{33.41} & \cellcolor{Gray}\textbf{35.09} & \cellcolor{Gray}\textbf{24.13} & \cellcolor{Gray}\textbf{19.35} & \cellcolor{Gray}\textbf{32.64} & \cellcolor{Gray}\textbf{28.77} & \cellcolor{Gray}\textbf{24.15} & \cellcolor{Gray}\textbf{26.58} \\  
\cmidrule(lr){2-11}
& \multirow{2}{*}{\shortstack{Stochas \\ Top-1}}& GTD \cite{zatsarynna2024gated}& 28.40 & 23.15 & 20.29 & 20.72 & 28.11 & 25.16 & 21.09 & 21.57 \\
& & \cellcolor{Gray}\textbf{IntenDiff (Ours)}& \cellcolor{Gray}\textbf{47.92} & \cellcolor{Gray}\textbf{39.62} & \cellcolor{Gray}\textbf{36.05} & \cellcolor{Gray}\textbf{32.40} & \cellcolor{Gray}\textbf{46.28} & \cellcolor{Gray}\textbf{45.32} & \cellcolor{Gray}\textbf{37.11} & \cellcolor{Gray}\textbf{34.81} \\  
\midrule
\multirow{11}{*}{\shortstack{DARai~\citep{kaviani2025hierarchical} \\ -\textit{coarse}}}  
& Determ
& RNN \cite{abu2018will} & 22.40 & 22.59 & 20.71 & 18.38 & 30.75 & 25.34 & 25.99 & 23.17 \\  
& & CNN \cite{abu2018will}& 13.28 & 13.70 & 12.99 & 13.90 & 19.85 & 16.68 & 18.69 & 17.48 \\  
& & FUTR \cite{gong2022future} & 25.05 & 25.11 & 24.48 & 23.18 & 40.71 & 33.57 & 33.43 & 30.79 \\  
& & AFFT \cite{zhong2023anticipative}& 23.14 & 24.78 & 23.62 & 21.02 & 33.82 & 29.25 & 28.33 & 25.45 \\
& & GTAN \cite{zatsarynna2024gated}& 27.70 & 29.13 & 27.35 & 26.11 & 42.47 & 42.45 & 42.27 & 34.37 \\ 
& & m\&m-Ant \cite{kim2025multi} & 25.75 & 25.70 & 24.24 & 23.12 & 42.00 & 34.71 & 34.49 & 31.34 \\  
& & R3D (RGB)~\citep{kim2025countering} & 31.52 & 30.52 & 28.48 & 26.66 & 44.01 & 37.10 & 37.58 & 34.44 \\
& & R3D~\citep{kim2025countering} & 33.44 & 32.14 & 30.56 & 29.59 & 46.29 & 42.05 & 43.41 & 40.25 \\ 
\cmidrule(lr){2-11}
& Stochas& GTD \cite{zatsarynna2024gated}& 30.83 & 30.63 & 28.35 & 28.42 & 35.24 & 29.49 & 31.29 & 28.29 \\
& & ActFusion \cite{gong2024actfusion}& 30.21 & 32.96 & 31.15 & 31.37 & 34.55 & 32.04 & 27.23 & 21.72 \\
& & \cellcolor{Gray}\textbf{IntenDiff (Ours)} & \cellcolor{Gray}\textbf{35.81} & \cellcolor{Gray}\textbf{35.67} & \cellcolor{Gray}\textbf{27.46} & \cellcolor{Gray}27.73 & \cellcolor{Gray}\textbf{49.10} & \cellcolor{Gray}\textbf{46.94} & \cellcolor{Gray}\textbf{45.73} & \cellcolor{Gray}\textbf{43.23} \\
\cmidrule(lr){2-11}
& \multirow{2}{*}{\shortstack{Stochas \\ Top-1}}& GTD \cite{zatsarynna2024gated}& 36.48 & 36.02 & 33.70 & 32.36 & 50.10 & 42.24 & 43.98 & 40.29 \\
& & \cellcolor{Gray}\textbf{IntenDiff (Ours)}& \cellcolor{Gray}\textbf{40.59} & \cellcolor{Gray}\textbf{38.01} & \cellcolor{Gray}\textbf{39.78} & \cellcolor{Gray}\textbf{38.58} & \cellcolor{Gray}\textbf{60.42} & \cellcolor{Gray}\textbf{60.11} & \cellcolor{Gray}\textbf{59.63} & \cellcolor{Gray}\textbf{55.78} \\  
\midrule
\multirow{15}{*}{Breakfast~\citep{kuehne2014language}} 
& Determ
& RNN \cite{abu2018will} 
 & 18.11 & 17.20 & 15.94 & 15.81 & 21.64 & 20.02 & 19.73 & 19.21 \\  
& & CNN \cite{abu2018will}  & 17.90 & 16.35 & 15.37 & 14.54 & 22.44 & 20.12 & 19.69 & 18.76 \\  
& & UAAA (mode) \cite{abu2019uncertainty}  & 16.70 & 15.40 & 14.50 & 14.20 & 20.70 & 18.30 & 18.40 & 16.90 \\  
& & Time-Cond. \cite{ke2019time}  & 18.40 & 17.20 & 16.40 & 15.80 & 22.80 & 20.40 & 19.60 & 19.80 \\ 
& & Temporal Agg.\cite{sener2020temporal}  & 24.20 & 21.10 & 20.00 & 18.10 & 30.40 & 26.30 & 23.80 & 21.20 \\  
 & & Cycle Cons\cite{abu2021long}  & 25.88 & 23.42 & 22.42 & 21.54 & 29.66 & 27.37 & 25.58 & 25.20 \\  
 & & A-ACT\cite{gupta2022act}  & 26.70 & 24.30 & 23.20 & 21.70 & 30.80 & 28.30 & 26.10 & 25.80 \\ 
& & FUTR \cite{gong2022future}  & 27.70 & 24.60 & 22.80 & 22.10 & 32.30 & 29.90 & 27.50 & 25.90 \\
& & AFFT \cite{zhong2023anticipative} & 20.55 & 20.76 & 20.66 & 20.79 & 20.72 & 20.72 & 20.74 & 21.27 \\ 
& & GTAN \cite{zatsarynna2024gated}  & 28.80 & 26.30 & 25.80 & 26.00 & 35.50 & 32.90 & 30.50 & 29.60 \\
\cmidrule(lr){2-11}
& Stochas
& Tri-gram \cite{abu2019uncertainty}& 15.40 & 13.70 & 12.90 & 11.90 & 19.30 & 16.60 & 15.80 & 13.90 \\
& & UAAA \cite{abu2019uncertainty}& 15.70 & 14.00 & 13.30 & 13.00 & 19.10 & 17.20 & 17.40 & 15.00 \\
& & GTD \cite{zatsarynna2024gated}& 24.20 & 22.00 & 21.40 & 20.60 & 29.10 & 26.80 & 25.30 & 24.20 \\
& & ActFusion \cite{gong2024actfusion}& 28.25 & 25.52 & 24.66 & 23.25 & 35.79 & 31.76 & 29.64 & 28.78\\
& & DIFFANT \cite{zhong2023diffant}& 25.33 & 24.59 & 24.39 & 22.74 & 32.13 & 31.83 & 31.18 & \textbf{30.77}\\
& & MANTA \cite{zatsarynna2025manta}& 27.70 & 25.30 & 24.60 & 23.80 & 34.20 & 30.90 & 29.10 & 27.70\\
& & MixANT \cite{wasim2025mixant}& \textbf{29.60} & \textbf{26.30} & 25.90 & 25.00 & 36.20 & 32.80 & 31.20 & 28.70\\
& & \cellcolor{Gray}\textbf{IntenDiff (Ours)} & \cellcolor{Gray}27.40 & \cellcolor{Gray}25.38 & \cellcolor{Gray}\textbf{25.90} & \cellcolor{Gray}\textbf{25.92} & \cellcolor{Gray}\textbf{39.80} & \cellcolor{Gray}\textbf{36.48} & \cellcolor{Gray}\textbf{32.52} & \cellcolor{Gray}28.78\\
\cmidrule(lr){2-11}
& \multirow{2}{*}{\shortstack{Stochas \\ Top-1}}& GTD \cite{zatsarynna2024gated}& 30.24 & 30.15 & 31.71 & 35.90 & 64.49 & \textbf{54.84} & \textbf{56.71} & \textbf{46.89} \\
& & \cellcolor{Gray}\textbf{IntenDiff (Ours)}& \cellcolor{Gray}\textbf{43.36} & \cellcolor{Gray}\textbf{37.16} & \cellcolor{Gray}\textbf{35.69} & \cellcolor{Gray}\textbf{40.34} & \cellcolor{Gray}\textbf{64.82} & \cellcolor{Gray}52.83 & \cellcolor{Gray}43.50 & \cellcolor{Gray}42.51 \\
 \midrule
\multirow{10}{*}{UTKinects~\citep{xia2012view}}  
& Determ
& RNN \cite{abu2018will} & 24.42 & 15.37 & 15.92 & 11.10 & 15.22 & 15.19 & 13.12 & 9.89 \\  
& & CNN \cite{abu2018will} & 25.00 & 16.60 & 14.79 & 11.07 & 15.10 & 16.67 & 14.29 & 8.08 \\ 
& & FUTR \cite{gong2022future} & 29.63 & 20.75 & 20.53 & 16.48 & 16.46 & 16.90 & 14.31 & 9.95 \\ 
& & AFFT \cite{zhong2023anticipative} & 25.00 & 16.67 & 16.67 & 12.50 & 16.67 & 16.67 & 14.29 & 10.00 \\ 
& & GTAN \cite{zatsarynna2024gated} & 34.38 & 35.71 & 39.54 & 34.17 & 28.27 & 32.36 & 27.22 & 21.16 \\
& & R3D (RGB)~\citep{kim2025countering} & 29.63 & 20.75 & 20.53 & 16.48 & 16.46 & 16.90 & 14.31 & 9.95 \\
& & R3D~\citep{kim2025countering} & 38.96 & 37.68 & 37.16 & 35.95 & 34.80 & 32.51 & 36.03 & 26.98 \\ 
\cmidrule(lr){2-11}
& Stochas& GTD \cite{zatsarynna2024gated}& 28.03 & 20.30 & 18.95 & 14.74 & 15.26 & 15.58 & 15.36 & 11.22\\
& & ActFusion \cite{gong2024actfusion}& 38.53 & 29.54 & 29.24 & 33.91 & 42.18 & 32.93 & 33.83 & 29.34 \\
& & \cellcolor{Gray}\textbf{IntenDiff (Ours)} & \cellcolor{Gray}\textbf{72.03} & \cellcolor{Gray}\textbf{55.51} & \cellcolor{Gray}\textbf{51.67} & \cellcolor{Gray}\textbf{40.52} & \cellcolor{Gray}\textbf{49.10} & \cellcolor{Gray}\textbf{50.45} & \cellcolor{Gray}\textbf{45.28} & \cellcolor{Gray}\textbf{41.41}\\
\cmidrule(lr){2-11}
& \multirow{2}{*}{\shortstack{Stochas \\ Top-1}}& GTD \cite{zatsarynna2024gated}& 28.16 & 20.95 & 18.38 & 14.59 & 14.38 & 15.93 & 15.82 & 11.42 \\
& & \cellcolor{Gray}\textbf{IntenDiff (Ours)}& \cellcolor{Gray}\textbf{76.36} & \cellcolor{Gray}\textbf{58.60} & \cellcolor{Gray}\textbf{54.93} & \cellcolor{Gray}\textbf{43.25} & \cellcolor{Gray}\textbf{56.48} & \cellcolor{Gray}\textbf{57.95} & \cellcolor{Gray}\textbf{51.00} & \cellcolor{Gray}\textbf{45.65} \\ 
\midrule
\multirow{10}{*}{NTURGBD~\citep{shahroudy2016ntu}}  
& Determ
& RNN \cite{abu2018will} 
 & 10.98 & 10.49 & 10.53 & 10.94 & 8.60 & 9.55 & 10.11 & 11.69 \\  
& & CNN \cite{abu2018will}  & 15.11 & 14.91 & 14.33 & 15.12 & 15.09 & 15.49 & 15.52 & 16.74 \\  
& & FUTR \cite{gong2022future}  & 18.59 & 18.56 & 18.61 & 18.61 & 20.04 & 20.13 & 20.07 & 20.11 \\
& & AFFT \cite{zhong2023anticipative} & 20.55 & 20.76 & 20.66 & 20.79 & 20.72 & 20.72 & 20.74 & 21.27 \\ 
& & GTAN \cite{zatsarynna2024gated}  & 18.93 & 18.51 & 18.55 & 18.70 & 21.63 & \textbf{21.72} & \textbf{21.95} & 20.93 \\
& & R3D (RGB)~\citep{kim2025countering} & 10.24 & 10.14 & 10.18 & 10.15 & 10.91 & 10.97 & 10.92 & 10.96 \\
& & R3D~\citep{kim2025countering} & \textbf{21.98} & 20.18 & 19.72 & 18.90 & \textbf{23.17} & 21.27 & 20.51 & 19.89 \\ 
\cmidrule(lr){2-11}
& Stochas
& GTD \cite{zatsarynna2024gated}& 14.40 & 15.57 & 16.59 & 16.38 & 15.09 & 16.11 & 15.69 & 14.67\\
& & ActFusion \cite{gong2024actfusion}& 15.06 & 15.06 & 15.15 & 15.12 & 15.06 & 15.18 & 15.15 & 15.12 \\
& & \cellcolor{Gray}\textbf{IntenDiff (Ours)} & \cellcolor{Gray}19.08 & \cellcolor{Gray}\textbf{21.04} & \cellcolor{Gray}\textbf{21.04} & \cellcolor{Gray}\textbf{20.82} & \cellcolor{Gray}18.00 & \cellcolor{Gray}22.04 & \cellcolor{Gray}21.97 & \cellcolor{Gray}\textbf{21.72} \\ 
\cmidrule(lr){2-11}
& \multirow{2}{*}{\shortstack{Stochas \\ Top-1}}& GTD \cite{zatsarynna2024gated}& 14.40 & 15.60 & 16.59 & 16.38 & 15.09 & 16.11 & 15.69 & 14.67 \\
& & \cellcolor{Gray}\textbf{IntenDiff (Ours)}& \cellcolor{Gray}\textbf{19.08} & \cellcolor{Gray}\textbf{21.04} & \cellcolor{Gray}\textbf{21.04} & \cellcolor{Gray}\textbf{20.82} & \cellcolor{Gray}\textbf{18.00} & \cellcolor{Gray}\textbf{22.04} & \cellcolor{Gray}\textbf{21.97} & \cellcolor{Gray}\textbf{21.72} \\ 
\midrule
\multirow{4}{*}{EGTEA+~\citep{li2021eye, li2018eye}}
& Stochas & GTD\cite{zatsarynna2024gated} & 2.45 & 1.92 & 1.68 & 1.48 & 2.47 & 2.47 & 2.29 & 1.79 \\
& & \cellcolor{Gray}\textbf{IntenDiff (Ours)} & \cellcolor{Gray}\textbf{11.72} & \cellcolor{Gray}\textbf{10.64} & \cellcolor{Gray}\textbf{10.81} & \cellcolor{Gray}\textbf{9.73} & \cellcolor{Gray}\textbf{11.03} & \cellcolor{Gray}\textbf{11.48} & \cellcolor{Gray}\textbf{11.12} & \cellcolor{Gray}\textbf{10.89} \\
\cmidrule(lr){2-11}
& \multirow{2}{*}{\shortstack{Stochas \\ Top-1}} & GTD\cite{zatsarynna2024gated} & 2.45 & 1.92 & 1.68 & 1.48 & 2.47 & 2.47 & 2.29 & 1.79 \\
& & \cellcolor{Gray}\textbf{IntenDiff (Ours)} & \cellcolor{Gray}\textbf{11.72} & \cellcolor{Gray}\textbf{10.64} & \cellcolor{Gray}\textbf{10.81} & \cellcolor{Gray}\textbf{9.73} & \cellcolor{Gray}\textbf{11.03} & \cellcolor{Gray}\textbf{11.48} & \cellcolor{Gray}\textbf{11.12} & \cellcolor{Gray}\textbf{10.89} \\
\bottomrule
\end{tabular}}
\vspace{-0.6cm}
\label{tab:main-experiment}
\end{table}
\vspace{0.1cm}
\noindent \textbf{Action Diffusion.}
We adopt a standard DDPM~\citep{ho2020denoising} with a predefined noise-variance schedule $\{\beta_\tau\}_{\tau=1}^{K}$, where $\beta_\tau \in (0,1)$ controls the amount of Gaussian noise added at diffusion step $\tau$. Let $A_{t+1:T}^{(0)}$ denote the clean future action sequence representation and $A_{t+1:T}^{(\tau)}$ its noised version at diffusion step $\tau$.
The closed-form equation of the forward Markov process is $q\!\left(A_{t+1:T}^{(\tau)} \mid A_{t+1:T}^{(0)}\right)
=
\mathcal{N}\!\Big(\sqrt{\bar{\alpha}_\tau}\,A_{t+1:T}^{(0)},\; (1-\bar{\alpha}_\tau)\mathbf{I}\Big)$,
where $\bar{\alpha}_\tau := \prod_{i=1}^{\tau}(1-\beta_i)$. The reverse denoiser $D_\phi$ predicts the clean action representation conditioned on the partial observation $\bm{F}$ and the uncertainty-aware conditioning token $\bar{m}_\ell$, denoted as: 
$\widehat{A}_{t+1:T}^{(0)} = D_\phi\!\left(A_{t+1:T}^{(\tau)},\, \bm{F},\, \mathrm{CATT}\!\left(\bar{m}_\ell\right),\, \tau \right)$.

\noindent \textbf{Training Action Diffusion.}
We train Action Diffusion with the standard denoising objective:
\begin{equation}
\mathcal{L}_{\text{act}}
=
\mathbb{E}_{\tau,\epsilon}\!\left[
\left\|
A_{t+1:T}^{(0)}
-
D_\phi\!\left(A_{t+1:T}^{(\tau)},\, \bm{F},\, \mathrm{CATT}\!\left(\bar{m}_\ell\right),\, \tau \right)
\right\|_2^2
\right],
\label{eq:act_loss}
\end{equation}
where $A^{(\tau)}=\sqrt{\bar{\alpha}_\tau}A^{(0)}+\sqrt{1-\bar{\alpha}_\tau}\,\epsilon$,
$\bar{\alpha}_\tau := \prod_{i=1}^{\tau}(1-\beta_i)$,
and $\epsilon\sim\mathcal{N}(0,\mathbf{I})$.
The overall training objective couples Intention Diffusion (Eq.~\eqref{eq:l_intent}) and Action Diffusion (Eq.~\eqref{eq:act_loss}):
\begin{equation}
\mathcal{L} = \mathcal{L}_{\text{intent}} + \lambda_{\text{act}}\,\mathcal{L}_{\text{act}}.
\label{eq:total_loss}
\end{equation}
\vspace{-0.7cm}
\section{Experiments}
\label{lab:experiments}
\subsection{Experimental Setup}
\noindent \textbf{Datasets.} We evaluate \textsc{IntenDiff} on five datasets with six settings, divided into two contrasting benchmark dataset groups: procedural datasets and atomic-action datasets. First, DARai~\citep{kaviani2025hierarchical}, Breakfast~\citep{kuehne2014language}, and EGTEA+~\citep{li2018eye, li2021eye} are procedural datasets where each video revolves around a global intention (\eg making scrambled eggs), within which actions unfold procedurally through sub-intentions (\eg cracking eggs) toward a global intention, reflecting real-world human behavior. We additionally experiment with two different label granularities (DARai-\textit{coarse} and DARai-\textit{fine-grained}), to examine the robustness of \textsc{IntenDiff} in fine-grained procedural setups. Second, to apply our method in real-world settings where global intention is not accessible, we also experiment with atomic-action datasets such as NTURGBD~\citep{shahroudy2016ntu} and UTKinect-Action3D~\citep{xia2012view}, where videos comprise independent actions (\eg sitting, picking up an object) without an overarching intention or progression within a video. For these datasets, we use the same prompt `a person is going to perform an activity' as the global intention. The detailed description of each dataset is in Appendix~\ref{supp:datasets}.

\vspace{0.05cm}
\noindent \textbf{Evaluation setup.}
We follow the long-term action anticipation framework protocol~\citep{abu2018will,abu2021long,sener2020temporal,ke2019time, gong2022future, zatsarynna2024gated, gong2024actfusion, kim2025multi, kim2025countering}. We set the observation rate $\alpha \in \{0.2, 0.3\}$ and prediction rate $\beta \in \{0.1, 0.2, 0.3, 0.5\}$, and measure mean over classes (MoC) for evaluation. Following~\citep{abu2019uncertainty, zatsarynna2024gated}, we report both average MoC and Top-1 MoC across 25 samples.

\newcommand{\fitminitable}[1]{\resizebox{\linewidth}{!}{#1}}

\newcommand{\tighttablebegin}{\begingroup\setlength{\tabcolsep}{3pt}\renewcommand{\arraystretch}{1.00}}
\newcommand{\tighttableend}{\endgroup}
\newcommand{\PanelW}{0.45\textwidth}
\newcommand{\ColSep}{1.9em}
\newlength{\PanelBodyH}
\setlength{\PanelBodyH}{2.4cm} 

\begin{table*}[t]
\centering
\captionsetup[sub]{position=bottom, justification=centering, singlelinecheck=false}

\renewcommand{\arraystretch}{1.0}
\begin{tabular}{@{}c@{\hspace{\ColSep}}c@{}}

\begin{minipage}[t]{\PanelW}\centering
\subcaptionbox{Cross-modal aligned space can better anchor intentions.\label{tab:clip}}{%
\fitminitable{%
\renewcommand{\arraystretch}{1.2}\setlength{\tabcolsep}{5pt}%
\begin{tabular}{@{}lcccccccc@{}}
\toprule
\multirow{2}{*}{Text encoder} & \multicolumn{4}{c}{$\beta (\alpha=0.2)$} & \multicolumn{4}{c}{$\beta (\alpha=0.3)$} \\  
\cmidrule(lr){2-5} \cmidrule(lr){6-9}
 & 0.1 & 0.2 & 0.3 & 0.5 & 0.1 & 0.2 & 0.3 & 0.5 \\
\midrule
MiniLM~\citep{wang2020minilm} & 20.20 & 16.29 & 14.00 & 12.24 & 22.18 & 18.06 & 16.17 & 14.86 \\
\midrule
\cellcolor{Gray}CLIP~\citep{radford2021learning} & \textbf{33.41} & \textbf{35.09} & \textbf{24.13} & \textbf{19.35} & \textbf{32.64} & \textbf{28.77} & \textbf{24.15} & \textbf{26.58} \\
\bottomrule
\end{tabular}}}
\end{minipage}
&
\begin{minipage}[t]{\PanelW}\centering
\subcaptionbox{Fine-tuning strategy.\label{tab:lora-dora}}{%
\fitminitable{%
\renewcommand{\arraystretch}{1.2}\setlength{\tabcolsep}{5pt}%
\begin{tabular}{@{}lcccccccc@{}}
\toprule
\multirow{2}{*}{Fine-tuning Method} & \multicolumn{4}{c}{$\beta (\alpha=0.2)$} & \multicolumn{4}{c}{$\beta (\alpha=0.3)$} \\  
\cmidrule(lr){2-5} \cmidrule(lr){6-9}
 & 0.1 & 0.2 & 0.3 & 0.5 & 0.1 & 0.2 & 0.3 & 0.5 \\
\midrule
LoRA~\citep{hu2022lora} & 33.01 & 23.81 & 19.60 & 16.48 & 27.10 & 22.20 & 18.72 & 22.44\\
\midrule
\cellcolor{Gray}DoRA~\citep{liu2024dora} & \textbf{33.41} & \textbf{35.09} & \textbf{24.13} & \textbf{19.35} & \textbf{32.64} & \textbf{28.77} & \textbf{24.15} & \textbf{26.58} \\
\bottomrule
\end{tabular}}}
\end{minipage}
\\[0.9em]

\begin{minipage}[t]{\PanelW}\centering
\subcaptionbox{Model scale matters.\label{tab:qwen}}{%
\parbox[t][\PanelBodyH][t]{\linewidth}{%
  \tighttablebegin
  \fitminitable{%
  \renewcommand{\arraystretch}{1.2}\setlength{\tabcolsep}{5pt}%
  \begin{tabular}{@{}lllcccccccc@{}}
  \toprule
  \multirow{2}{*}{Dataset} & \multirow{2}{*}{VLM Model} & \multirow{2}{*}{Param} & \multicolumn{4}{c}{$\beta (\alpha=0.2)$} & \multicolumn{4}{c}{$\beta (\alpha=0.3)$} \\  
  \cmidrule(lr){4-7} \cmidrule(lr){8-11}
   &  &  & 0.1 & 0.2 & 0.3 & 0.5 & 0.1 & 0.2 & 0.3 & 0.5 \\  
  \midrule
  \multirow{2}{*}{\shortstack{DARai~\citep{kaviani2025hierarchical} \\ (Coarse)}}  
   & \cellcolor{Gray}Qwen2.5VL~\citep{bai2025qwen2} & \cellcolor{Gray}3B & \textbf{35.81} & \textbf{35.67} & 27.46 & 27.73 & \textbf{49.10} & \textbf{46.94} & 45.73 & 43.23 \\ 
   & Qwen2VL~\citep{wang2024qwen2} & 7B  & 34.76 & 34.83 & \textbf{35.77} & \textbf{34.20} & 50.53 & 42.53 & \textbf{46.95} & \textbf{49.75}\\ 
  \midrule
  \multirow{3}{*}{\shortstack{DARai~\citep{kaviani2025hierarchical} \\ (Fine-grained)}}  
  & Qwen2VL~\citep{wang2024qwen2} & 2B & 28.34 & 22.49 & 20.44 & \textbf{18.50} & 28.48 & 23.90 & 19.92 & 19.57 \\
   & Qwen2.5VL~\citep{bai2025qwen2} & 3B & 24.66 & 24.39 & 21.63 & 17.21 & 25.26 & 23.03 & 19.27 & 15.64\\  
   & \cellcolor{Gray}Qwen2VL~\citep{wang2024qwen2} & \cellcolor{Gray}7B & \textbf{33.41} & \textbf{35.09} & \textbf{24.13} & \textbf{19.35} & \textbf{32.64} & \textbf{28.77} & \textbf{24.15} & \textbf{26.58} \\ 

  \bottomrule
  \end{tabular}}%
  \tighttableend
}} 
\end{minipage}
&
\begin{minipage}[t]{\PanelW}\centering
\subcaptionbox{Effect of sub-intentions and language model.\label{tab:sub-intention-modeling}}{%
\parbox[t][\PanelBodyH][t]{\linewidth}{%
  \tighttablebegin
  \fitminitable{%
  \renewcommand{\arraystretch}{1.2}\setlength{\tabcolsep}{5pt}%
  \begin{tabular}{@{}lcccccccc@{}}
  \toprule
  \multirow{2}{*}{Methods} & \multicolumn{4}{c}{$\beta (\alpha=0.2)$} & \multicolumn{4}{c}{$\beta (\alpha=0.3)$} \\  
  \cmidrule(lr){2-5} \cmidrule(lr){6-9} 
   &  0.1 & 0.2 & 0.3 & 0.5 & 0.1 & 0.2 & 0.3 & 0.5 \\  
  \midrule
  Without Intention & 18.13 & 15.18 & 16.55 & 14.62 & 15.14 & 15.76 & 12.98 & 14.12 \\ 
  Only Global Intention & 21.47 & 18.27 & 18.97 & 17.88 & 19.59 & 17.76 & 16.49 & 18.21 \\ 
  \midrule
  \textbf{\textsc{IntenDiff}} (Sub-Intention) & 23.78 & 20.24 & 18.60 & 14.12 & 25.31 & 23.77 & 19.90 & 16.69 \\   
  \quad + Frozen VLM & 29.00 & 20.07 & 18.42 & 13.64 & 30.61 & 26.43 & 20.39 & 22.02 \\  
  \cellcolor{Gray}\quad + Fine-tune VLM (DoRA) &  \textbf{33.41} & \textbf{35.09} & \textbf{24.13} & \textbf{19.35} & \textbf{32.64} & \textbf{28.77} & \textbf{24.15} & \textbf{26.58} \\
  \quad + Fine-tune VLM (DoRA + VLM projector) & 31.52 & 20.61 & 20.01 & 15.50 & 26.93 & 22.95 & 19.17 & 21.02 \\
  \bottomrule
  \end{tabular}}%
  \tighttableend
}} 
\end{minipage}

\end{tabular}
\vspace{-0.2cm}
\caption{\textbf{Model ablations.} Default settings are highlighted in \textcolor{Gray}{color}. See the appendix for additional ablations.}
\vspace{-0.2cm}
\label{tab:ablations-2x2}
\end{table*}

\vspace{0.05cm}
\noindent \textbf{Implementation Details.} We use a frozen CLIP~\citep{radford2021learning} ViT-B/32 as a text encoder to imbue global intention into the model. For the vision-language model, we fine-tune Qwen2.5VL~\citep{bai2025qwen2} 3B on DARai (coarse) and Qwen2VL~\citep{wang2024qwen2} 7B for the other datasets. As fine-tuning the entire set of VLM parameters can be computationally inefficient and prone to catastrophic forgetting~\citep{kirkpatrick2017overcoming}, we leverage parameter-efficient fine-tuning with DoRA~\citep{liu2024dora}. We report ablations over text encoders, VLM models, and fine-tuning strategies in Tables~\ref{tab:clip},~\ref{tab:qwen},~\ref{tab:lora-dora}, respectively.

\noindent \textbf{Hyperparameter Details.} For the diffusion model inputs, we use pretrained I3D~\citep{carreira2017quo} features as in~\citep{gong2024actfusion, gong2022future, zatsarynna2024gated, kim2025multi, kim2025countering} on the breakfast dataset, and ResNet features as~\citep{kim2025multi, kim2025countering} for the other datasets. To match temporal resolutions for each dataset, the sampling rates are set to 15 for DARai, 3 for Breakfast, and 1 for UTKinects and NTURGBD. During training, the observation rate $\alpha$ is set to $\alpha \in \{0.2, 0.3, 0.5\}$, while the prediction rate $\beta$ is fixed at 0.5. For UTKinects, to further augment the training dataset, we use the observation rate $\alpha \in \{0.2, 0.25, 0.3, 0.35, 0.4, 0.45, 0.5, 0.55\}$. Models are trained for 100 epochs, with AdamW~\citep{loshchilov2017decoupled} optimizer, a learning rate of $5\times10^{-4}$, a batch size of 8, with a plateau-based learning rate scheduler. Experiments are conducted on one NVIDIA H100-SXM5-80GB GPU.

\begin{table}[t!]
\centering
\renewcommand{\arraystretch}{1.2}
\scalebox{0.51}{
\begin{tabular}{@{}lcccccccc@{}}
\toprule
\multirow{2}{*}{Methods} & \multicolumn{4}{c}{$\beta (\alpha=0.2)$} & \multicolumn{4}{c}{$\beta (\alpha=0.3)$} \\  
\cmidrule(lr){2-5} \cmidrule(lr){6-9} 
 &  0.1 & 0.2 & 0.3 & 0.5 & 0.1 & 0.2 & 0.3 & 0.5 \\  
\midrule
 Supervised w/ human-validated label~\citep{ecnr-hy49-24} & 27.23 & 19.23 & 18.35 & \textbf{19.44} & 18.75 & 19.10 & 15.84 & 15.52 \\ 
 \midrule
 \rowcolor{Gray} \textbf{Without human annotated label (Ours)} & \textbf{33.41} & \textbf{35.09} & \textbf{24.13} & 19.35 & \textbf{32.64} & \textbf{28.77} & \textbf{24.15} & \textbf{26.58} \\  
\bottomrule
\end{tabular}}
\caption{\textbf{Data ablations.} Comparison between supervised training with human-validated DARai L2 labels~\citep{ecnr-hy49-24} and our self-supervised training method, under different $(\alpha,\beta)$ settings. }
\vspace{-0.4cm}
\label{tab:supervised-vs-selfsupervised}
\end{table}

\subsection{Quantitative Analysis}
\noindent \textbf{State-of-the-art comparison.} Table \ref{tab:main-experiment} compares \textsc{IntenDiff} with prior methods across five datasets and six benchmark settings. \textsc{IntenDiff} achieves new SOTA by showing competitive MoC across both procedural (DARai, Breakfast, and EGTEA+) and atomic-action benchmarks (UTKinects and NTURGBD), with particularly strong margin on UTKinects. This indicates that producing a short-term motion intent helps anticipate the next action, even beyond intention-driven scenarios. Performance nevertheless varies across datasets and prediction horizons, and we discuss the corresponding failure cases in Section \ref{supp:discussion}.

\vspace{0.05cm}
\noindent \textbf{Ablation Study.} We show extensive ablations on model design (Table~\ref{tab:ablations-2x2}) and training datasets (Table~\ref{tab:supervised-vs-selfsupervised}). First, Table~\ref{tab:ablations-2x2} shows extensive model ablation studies to isolate the effect of text encoders (Table~\ref{tab:clip}), VLM fine-tuning strategies (Table~\ref{tab:lora-dora}), VLM backbone (Table~\ref{tab:qwen}), and the components of \textsc{IntenDiff} (Table~\ref{tab:sub-intention-modeling}). Then, Table~\ref{tab:supervised-vs-selfsupervised} shows effectiveness of our generated sub-intentions in a label-free manner over human-validated labels. All experimental settings are the same as Section~\ref{lab:experiments} unless otherwise stated.

\noindent \textbf{Cross-modal aligned space can better anchor intentions.} In Table~\ref{tab:clip}, we compare a language-only distilled encoder (MiniLM~\citep{wang2020minilm}) with a vision-language aligned encoder (CLIP~\citep{radford2021learning}) to test the effect of vision-language-aligned space for injecting global intentions to our model. CLIP consistently outperforms MiniLM across all $\beta$ and both $\alpha$ settings, yielding the strongest overall accuracy.

\noindent \textbf{Fine-tuning strategy.} Table~\ref{tab:lora-dora} contrasts two parameter-efficient adapters: LoRA~\citep{hu2022lora} and DoRA~\citep{liu2024dora} for fine-tuning the VLM. DoRA consistently outperforms LoRA. We conjecture that, in sub-intention vs. text alignment where angular corrections are important, DoRA preserves the pre-trained weight magnitude while selectively rotating directions in low-rank subspaces.

\noindent \textbf{Model scale matters.} Table~\ref{tab:qwen} analyzes different VLM backbones across datasets and label granularities. In general, both on procedural datasets (DARai) and atomic-action datasets (UTKinects), larger models yield improvements over 2B and 3B across most horizons. However, on DARai–\textit{coarse}, the 3B model outperforms 7B model. We conjecture that, when the supervision is coarse, a larger model can overfit to spurious alignments while training.

\noindent \textbf{Global intention vs. Sub-intentions.} Table~\ref{tab:sub-intention-modeling} (1-3 lines) suggests that moving from `Without intention' to `Only Global intention' improves accuracy, confirming that conditioning on intention is beneficial in action anticipation. Also, replacing a single global intention with sub-intention diffusion yields further gains across horizons, showing that sub-intentions are more informative than a static intention. 

\noindent \textbf{Language helps anticipation.} Table~\ref{tab:sub-intention-modeling} (3-4 lines) further shows that aligning intentions with language space improves accuracy. Especially, the more aligned with language space ($\alpha=0.3$), the more performance gap exists. Also, (4-5 lines) suggests that fine-tuning further helps language-intention alignment. However, fine-tuning  the VLM's projector layer decreases the performance. We conjecture that fine-tuning both backbone and projector leads to training instability.

\noindent \textbf{Effectiveness of generated sub-intention labels.} Table~\ref{tab:supervised-vs-selfsupervised} compares training the model (i) directly with the human-annotated DARai L2 labels~\citep{ecnr-hy49-24} and (ii) with our label-free sub-intention framework. For a fair comparison, we keep the settings identical and simply swap the supervision from L2 labels to our sub-intention embedding during uncertainty-aware conditioning. Despite being obtained in a label-free manner, \textsc{IntenDiff} yields consistently higher performance across all settings than using L2 labels, indicating that \textsc{IntenDiff} provides a more intention-aware signal that is helpful for long-horizon prediction.
\vspace{-0.1cm}
\subsection{Uncertainty Analysis}
\label{lab:uncertainty}
\begin{figure}[t]
\centering
\includegraphics[width=\linewidth]{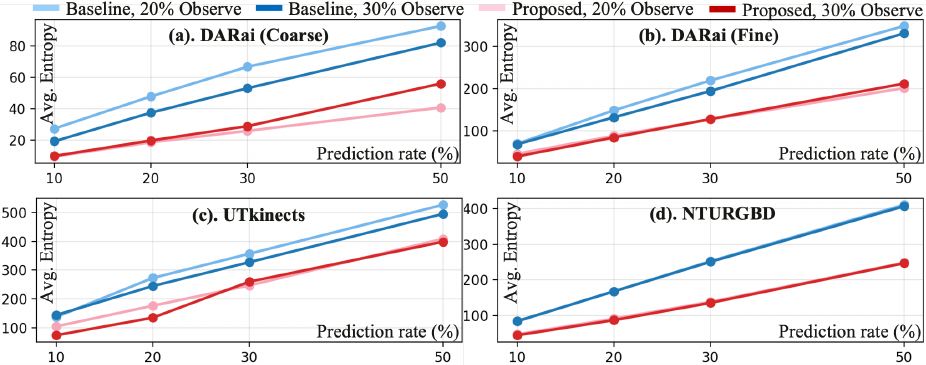}
\caption{This figure shows uncertainty across action samples across different observation rates and prediction rates. Our method maintains substantially lower entropy across all settings compared to baseline (GTD), indicating that our sub-intention modeling and uncertainty-aware conditioning produce more coherent and certain action predictions even in long-horizon scenarios.}
\label{fig:uncertainty}
\vspace{-0.5cm}
\end{figure}

\begin{figure}[t]
\centering
\vspace{-0.5cm}
\includegraphics[width=\linewidth]{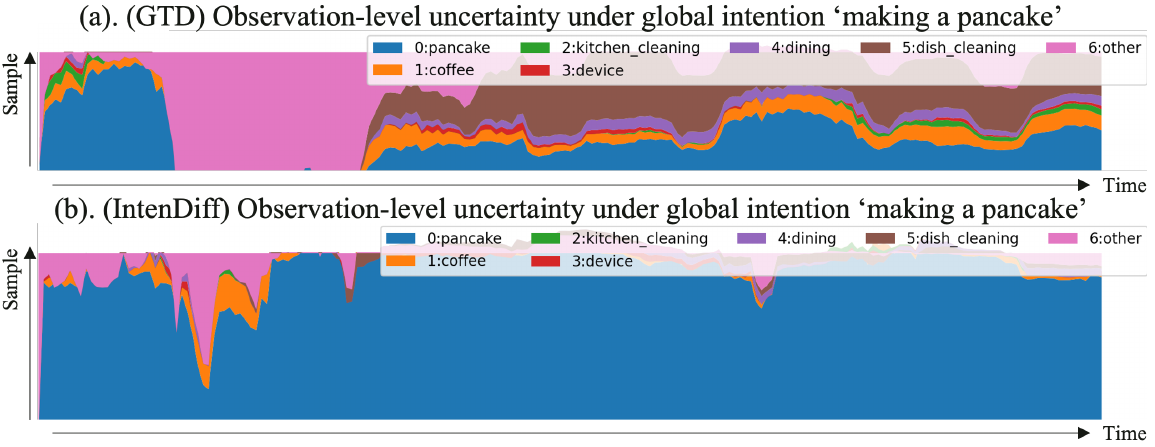}
\caption{Uncertainty over time given the global intention `making a pancake'. (a) Baseline method (GTD) produces samples that are not consistent with the global intention. As a result, it exhibits high observation-level uncertainty across samples as time progresses. (b) \textsc{IntenDiff} maintains lower uncertainty and produces action samples aligned with the global intention.}
\label{fig:semantic-uncertainty}
\vspace{-0.5cm}
\end{figure}

Figure~\ref{fig:uncertainty} reports the average entropy of action predictions in varied observation and prediction rates. Across all datasets (procedural and atomic-action), observation ratios, and prediction ratios, our method consistently produces substantially lower entropy than the baseline, indicating that intention-level uncertainty-aware conditioning leads to more certain and coherent hypotheses even when predicting far into the future. Notably, Figure~\ref{fig:semantic-uncertainty} visualizes observation-level uncertainty under a shared global intention (`making a pancake'). The baseline architecture exhibits ambiguous predictions, while \textsc{IntenDiff} maintains a much more concentrated distribution that is also aligned well with the overall intention. 
\begin{figure}[t]
\centering
\includegraphics[width=\linewidth]{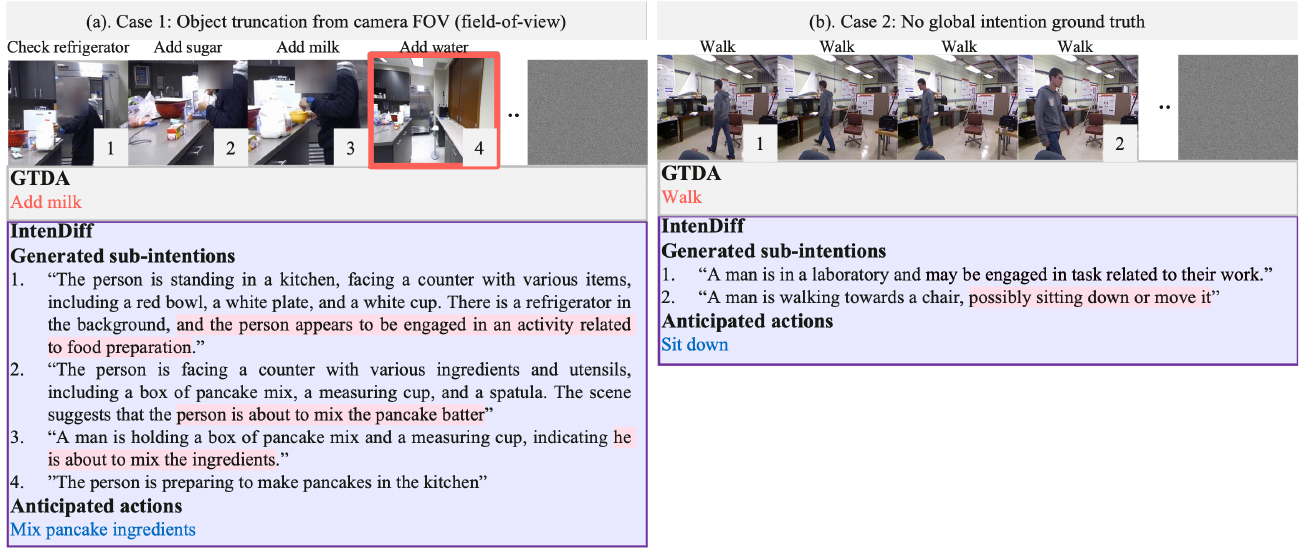}
\vspace{-0.5cm}
   \caption{This figure shows robustness under challenging observation conditions. (a) This case reflects when object truncation happens due to camera FOV (field-of-view). \textsc{IntenDiff} generates a sequence of semantically consistent action predictions aligned with the sub-intentions even when key objects become invisible. (b) This case shows when global intention supervision is not available. \textsc{IntenDiff} robustly infers plausible sub-intentions and anticipates the correct action from them.}
\label{fig:robustness}
\vspace{-0.7cm}
\end{figure}
\vspace{-0.1cm}
\subsection{Robustness}
Real-world action anticipation often occurs under imperfect observations, including object truncation, partial visibility, or missing global intention cues. Figure~\ref{fig:robustness} illustrates two representative challenging cases and highlights the robustness of \textsc{IntenDiff} arising from modeling intention-level uncertainty. In Figure~\ref{fig:robustness}(a), a person disappears from the camera’s field-of-view. However, \textsc{IntenDiff} effectively generates a sequence of consistent sub-intentions that remain aligned with the underlying sub-intentions (``mixing the batter, mixing ingredients''). In UTKinects and NTURGBD datasets in Table~\ref{tab:main-experiment}, the global intention is unavailable. However, \textsc{IntenDiff} outperforms other techniques across all architectures. Similarly, Figure~\ref{fig:robustness}(b) considers a setting where no global intention label is provided. Compared to GTD, \textsc{IntenDiff} infers meaningful sub-intentions such as ``possibly sitting down" which aligns with the future actions. This demonstrates that sub-intention diffusion can infer intentions directly from partial observations even without explicit global intention supervision.
\vspace{-0.2cm}
\section{Conclusion}
We present \textsc{IntenDiff}, which shifts uncertainty modeling in action anticipation from being confined to observation-level evidence to explicitly accounting for time-evolving intentions. This coupling produces robust long-horizon action anticipation under partial observability. Across six benchmarks, \textsc{IntenDiff} sets new state-of-the-art gains.
\clearpage
{
    \small
    \bibliographystyle{ieeenat_fullname}
    \bibliography{main}
}
\clearpage
\setcounter{page}{1}
\section{Supplementary}
\noindent The appendix includes the following sections:
\begin{itemize}
    \item \S~\ref{lab:more-related-works} More Related Works
    \item \S~\ref{sec:detailed-arc} Model Details
    \item \S~\ref{supp:datasets} Data Details
    \item \S~\ref{supp:training} Training Details
    \item \S~\ref{supp:quantitative} More Quantitative Results
    \item \S~\ref{supp:ablations} More Ablations
    \item \S~\ref{supp:qualitative} More Qualitative Results
    \item \S~\ref{supp:pf_definition_1} Derivation of \textbf{\textit{Definition 1}}
    \item \S~\ref{supp:pf_definition_2} Derivation of \textbf{\textit{Definition 2}}
    \item \S~\ref{supp:pf_eq_7} Derivation of Eq.~\eqref{eq:dispersion_scaling}
    \item \S~\ref{supp:pf_eq_9} Analysis of Eq.~\eqref{eq:intention_inconsistent}
    \item \S~\ref{supp:discussion} Discussion
    \item Notation (Table~\ref{tab:notation_summary})
\end{itemize}

\section{More Related Works}
\label{lab:more-related-works}
\subsection{Diffusion} Diffusion probabilistic models~\citep{song2020score, song2019generative, sohl2015deep, ho2020denoising, ramesh2022hierarchical} are generative frameworks capable of modeling the stochastic nature of real-world processes~\citep{zatsarynna2024gated}. Diffusion models learn to map Gaussian noise samples $x_T \sim \mathcal{N}(0, \mathbf{I})$ 
to realistic data samples $x_0 \sim q(x)$ in an iterative manner using a reverse Markov chain parameterized by $\theta$. The generative process is defined as $p_\theta(x_{0:T}) = p_\theta(x_T)
\prod_{t=1}^{T} p_\theta(x_{t-1}\mid x_t)$ where
$p_\theta(x_{t-1}\mid x_t) =
\mathcal{N}\!\big(x_{t-1};\, \mu_\theta(x_t, t),\, \Sigma_\theta(x_t, t)\big)$.
Here, $\mu_\theta$ and $\Sigma_\theta$ are learnable transition parameters predicted by a neural network. Starting from random Gaussian noise $x_T$, the model sequentially denoises the latent variable to recover samples from the data distribution $q(x_0)$. To learn these parameters, a forward Markov process is defined that gradually adds Gaussian noise to the data, according to a fixed variance schedule $\beta_1, \dots, \beta_T$ by $q(x_{1:T}\mid x_0) = \prod_{t=1}^{T} q(x_t\mid x_{t-1})$, where
$q(x_t\mid x_{t-1}) = \mathcal{N}\!\big(x_t;\, \sqrt{1-\beta_t}\,x_{t-1},\, \beta_t \mathbf{I}\big)$.
This process defines a sequence of increasingly noisy latent variables $\{x_t\}_{t=1}^{T}$, 
where the variance schedule $\beta_t$ controls the noise level at each step~\citep{zatsarynna2024gated}. Through this iterative denoising procedure, diffusion models can capture the stochastic nature of real-world data distributions. Owing to the stochastic sampling capability, recent works extend this formulation to the temporal domain, applying diffusion to procedure planning~\citep{wang2023pdpp}, motion anticipation~\citep{barquero2023belfusion, tanke2023social, xu2022stochastic}, temporal action segmentation~\citep{liu2023diffusion, gong2024actfusion}, and action anticipation~\citep{zatsarynna2024gated, gong2024actfusion, wasim2025mixant, zatsarynna2025manta}. In action anticipation, diffusion frameworks offer a natural way to handle uncertain future outcomes by generating multiple future samples~\citep{zatsarynna2024gated, gong2024actfusion, wasim2025mixant, zatsarynna2025manta}. In this paper, we build on this line and introduce a hierarchical diffusion framework that jointly models probabilistic sub-intentions and probabilistic future actions for long-horizon action anticipation.

\section{Model Details}
\label{sec:detailed-arc}
\label{lab:model-details}
We present additional details about global-intention-aware conditioning (Figure~\ref{fig:flowchart} (a)) and uncertainty-aware conditioning mechanism (Figure~\ref{fig:level2-arc}) in the main paper.

\begin{figure}[t]
\centering
\includegraphics[width=\linewidth]{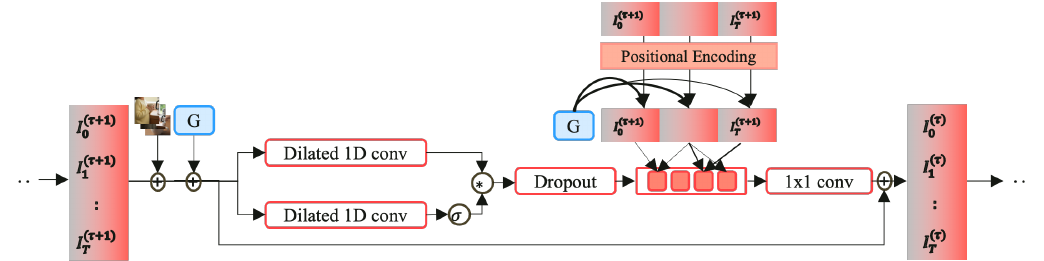}
   \caption{Overview of global intention conditioning in the sub-intention diffusion stage. At each diffusion step $\tau$, the sub-intention generator takes the self-conditioned sub-intention sequence $I^{(\tau+1)}_{0:T}$, and applies causal attention to the global intention $G$. The attention output is fused to produce the updated sub-intention sequence $I^{(\tau)}_{0:T}$, keeping the sampled sub-intentions temporally consistent and semantically aligned with the global intention.}
\label{fig:level1-arc}
\vspace{-0.2cm}
\end{figure}
\vspace{0.2cm}
\noindent \textbf{Global intention conditioning in sub-intention diffusion.}
Figure~\ref{fig:level1-arc} describes how the sub-intention at diffusion step $\tau$ is generated. At each step, the sub-intention generator takes the sub-intention vector from the self-conditioning vector \(I^{\tau+1}_{0:T}\) and conditions it on the global intention $G$ through causal attention. This allows sub-intention vectors to remain semantically aligned with the global intention. Concretely, as shown in Figure~\ref{fig:level1-arc}, at each stage, a causal attention module facilitates attention between self-conditioning vectors which serves as query and the global intention \(G\) which serves as key and value in a multi-head attention layer. The attention output is then added with the visual features inside the gating mechanism~\citep{zatsarynna2024gated}.

\vspace{0.2cm}
\noindent \textbf{Tangent estimation details.}
We use $S$ stochastic sub-intention trajectories to estimate the local tangent structure $\Pi_\ell$ (depicted in Figure~\ref{fig:figure2}) at each time step, where $S$ denotes the number of sampled sub-intention trajectories drawn from Intention Diffusion. The tangent basis $\Pi_\ell$ is computed from residuals $r_\ell^{(s)}=\hat I_\ell^{(s)}-\mu_\ell$, where both $\hat I_\ell^{(s)}$ and $\mu_\ell$ lie in the normalized VLM-aligned space. This tangent estimation is performed sample-wise for each video instance and each time step $\ell$, so that $\Pi_\ell$ captures the local intention-consistent directions specific to each anchor-centered semantic subspace. Since the local semantic structure is estimated from a finite number of stochastic samples, we use truncated SVD with a fixed rank $m_{\max}=16$ to obtain a low-rank approximation of the dominant local variation directions around $\mu_\ell$. We provide the detail algorithm in Section~\ref{supp:pf_definition_2} and Algorithm~\ref{alg:emp_tangent}.

Note that, the tangent basis $\Pi_\ell$ is computed only for uncertainty measurement and analysis, and is not used as a trainable module with backpropagation through the SVD operation.

\vspace{0.2cm}
\noindent \textbf{Sub-intention conditioning in action diffusion.}
Uncertainty-aware conditioning (Figure~\ref{fig:level2-arc}) aims to integrate intention-level uncertainty into the diffusion framework and balance observed evidence with sub-intention representations. For the action diffusion stage, we use the sampled sub-intention vector $I_{0:T}^{(\tau)}$ as a key and value under a causal mask. That is, the feature at the action time step \(t\) is allowed to attend only to \(I_{0}^{(\tau)},\dots,I_T^{(\tau)}\). As described in Figure~\ref{fig:level2-arc}, to realize this self-intention conditioning, we build the action diffusion generator on a modified Gating mechanism~\citep{zatsarynna2024gated}. First, two dilated 1D convolutions learn the temporal structure of the sequence. Then, we imbue the sampled sub-intention vector $I_{0:T}^{(\tau)}$ via causal attention on top of these temporally organized features, so that at each time step the network can selectively emphasize which intention is most relevant to the current pattern. A subsequent \(1\times1\) convolution then recombines features that have been steered by these gating along the channel dimension.

For Table~\ref{tab:alpha_perf} and Table~\ref{tab:correlation}, Pearson correlations are computed between the uncertainty and the corresponding uncertainty-aware attention magnitude at the matched video time step $\ell$. Each pair is collected per video instance and per video time step, and the final correlation is computed over the resulting set of pairs within each dataset split. We report the attention magnitude after aggregating the causal attention weights across attention heads and layers into a single scalar per video time step.

\section{Data Details}
\label{supp:datasets}
\begin{table}[t]
\centering
\resizebox{\linewidth}{!}{%
\begin{tabular}{lcccccc}
\toprule
& DARai--coarse & DARai--fine & Breakfast & EGTEA+ & NTURGBD & UTKinects \\
\midrule
Type &
procedural &
procedural &
procedural &
procedural &
atomic &
atomic \\
Global intention &
\textcolor{green!60!black}{(o)} &
\textcolor{green!60!black}{(o)} &
\textcolor{green!60!black}{(o)} &
\textcolor{green!60!black}{(o)} &
\textcolor{red!70!black}{(x)} &
\textcolor{red!70!black}{(x)} \\
\bottomrule
\end{tabular}%
}
\caption{This table shows the overview of datasets, describing their type (procedural vs.\ atomic), and whether a global intention is defined within the dataset.}
\label{tab:datasets-intention}
\end{table}

Table~\ref{tab:datasets-intention} details the overview of the datasets in Table~\ref{tab:main-experiment}. To test the real-world situation where an explicit global intention may not be available, we additionally experiment with atomic-action datasets, which have no global intention within the dataset. In this case, the global intention prompt $G$ is treated as a weak prior over generic human activity. Accordingly, $\mathcal{S}_G$ becomes broader and less task-specific, providing a looser semantic subspace around the observed actions.

\vspace{0.1cm}
\noindent \textbf{DARai}~\citep{kaviani2025hierarchical} offers realistic, untrimmed, continuous videos that closely resemble real-world human behavior, without artificial segmentation. It comprises 2 exocentric views, 50 participants, 150 action classes, and 3 levels of hierarchical labels. In our experiments, we consider two different granularity settings: a coarse and a fine-grained setup.

\vspace{0.1cm}
\noindent \textbf{Breakfast}~\citep{kuehne2014language} is one of the largest and diverse benchmarks for action anticipation, comprising 1,712 videos of 52 individuals, 18 distinct kitchen environments, and 3 levels of hierarchical labels.

\vspace{0.1cm}
\noindent \textbf{EGTEA+}~\citep{li2021eye} is also one of the large-scale egocentric action dataset for meal preparation, containing 28 hours of videos from 86 sessions of 32 subjects across 7 recipes. It provides fine-grained action annotations together with gaze tracking data and sparse hand masks, covering 10,321 action instances from 106 categories.

\vspace{0.1cm}
\noindent \textbf{NTURGBD}~\citep{shahroudy2016ntu} is one of the largest and most diverse action recognition datasets. It contains 56,880 video samples spanning 60 action classes performed by 40 subjects from 80 viewpoints.

\vspace{0.1cm}
\noindent \textbf{UTKinect-Action3D}~\citep{xia2012view} features 10 action types, each performed twice by 10 subjects from multiple viewpoints. The dataset poses additional challenges due to actor-dependent variations, occlusions from human-object interactions, and frequent out-of-view body parts.

\section{Training Details}
\label{supp:training}


\begin{figure}[t]
\centering
\begin{tcolorbox}[
    width=\linewidth,        
    colback=gray!10,
    colframe=black!80,
    arc=3mm,                 
    boxrule=0.5pt,
    title={Prompt Design},
    colbacktitle=gray!25,
    coltitle=black,
    fonttitle=\bfseries\normalsize,
    center title,
    left=2mm, right=2mm, top=2mm, bottom=2mm
]
\scriptsize\ttfamily
\raggedright                 
<system> Output a fine-grained intention based only on visible evidence. </system>\\[0.6em]
<user><image>"<image-placeholder>"</image></user>\\[0.3em]
<user><text> Global intention: \$global\_intention\$. Frame \$t\$/\$T\$. Do not repeat global intention. Respect temporal logic. </text></user>
\end{tcolorbox}
\caption{Prompt for training VLM in \textsc{IntenDiff}.}
\label{fig:prompt}
\end{figure}
\noindent \textbf{Prompt design.} As depicted in Figure~\ref{fig:prompt}, we describe the prompt design used to extract sub-intentions that bridge the global intention and the next few actions. Our design follows three principles: (1) produce short, clause-level descriptions considering training time. (2) Condition on both the observed visuals and the global intention. (3) Data-agnostic prompts. We do not hand-engineer dataset-specific keywords or label names into the prompts. All templates above are shared across benchmarks, ensuring that any performance gains arise from intention modeling rather than prompt engineering. Each prompt is embedded in the VLM text space, which is used as a weak supervision signal for sub-intention grounding and for constructing the contrastive alignment loss.

\vspace{0.2cm}
\noindent \textbf{Implementation of \textsc{IntenDiff}.} Algorithm~\ref{alg:intendiff_training} details training procedure of \textsc{IntenDiff}, and Algorithm~\ref{alg:intendiff_eval} shows inferencing of \textsc{IntenDiff}.

\begin{algorithm}[ht!]
\caption{Training of \textsc{IntenDiff}}
\label{alg:intendiff_training}
\small
\begin{algorithmic}[1]
\Require Observed video frames $\bm{F}$, global intention $G$, ground-truth future actions $A_{t+1:T}$
\Ensure Trained model

\State Encode observed video $\bm{F}$ and global intention $G$
\State Run Intention Diffusion conditioned on $G$ to generate sub-intentions $I_{0:T}^{(\tau)}$
\State Project sub-intention features into the aligned semantic space
\State Compute $\mathcal{L}_{\text{global}}$ and $\mathcal{L}_{\text{vlm}}$
\State Form intention diffusion training objective $\mathcal{L}_{\text{intent}} \gets \mathcal{L}_{\text{global}} + \mathcal{L}_{\text{vlm}}$
\State Construct uncertainty-aware conditioning tokens from the aligned $I_{0:T}^{(\tau)}$:
\[
m_\ell^{(s)} \gets \gamma \mu_\ell + (1-\gamma)\hat I_\ell^{(s)}, \quad \ell=0,\dots,T
\]
\State Aggregate sampled conditioning tokens:
\[
\bar m_\ell \gets \mathrm{MLP}(\{m_\ell^{(s)}\}_{s=1}^{S})
\]
\State Run Action Diffusion conditioned on $\{\bar m_\ell\}_{\ell=0}^{T}$
\State Compute action denoising loss $\mathcal{L}_{\text{act}}$
\State Form total training objective:
\[\mathcal{L} \gets \mathcal{L}_{\text{intent}} + \lambda_{\text{act}}\mathcal{L}_{\text{act}}\]
\State Update all trainable parameters by backpropagation
\State \Return trained model
\end{algorithmic}
\end{algorithm}

\begin{algorithm}[ht!]
\caption{Evaluation of \textsc{IntenDiff}}
\label{alg:intendiff_eval}
\small
\begin{algorithmic}[1]
\Require Observed video $\bm{F}$, global intention $G$, number of samples $S$
\Ensure Future action prediction $A_{t+1:T}$

\State Encode $\bm{F}$ and $G$
\State Sample $S$ sub-intention trajectories $\{I_{0:T}^{(0,s)}\}_{s=1}^{S}$ from Intention Diffusion
\For{each time step $\ell = 0,\dots,T$}
    \For{$s=1,\dots,S$}
        \State Obtain aligned sub-intention representation $\hat I_\ell^{(s)}$
        \State Form $m_\ell^{(s)} \gets \gamma \mu_\ell + (1-\gamma)\hat I_\ell^{(s)}$
    \EndFor
    \State Aggregate $\bar m_\ell \gets \mathrm{MLP}(\{m_\ell^{(s)}\}_{s=1}^{S})$
\EndFor
\State Predict $A_{t+1:T}$ using Action Diffusion conditioned on $\{\bar m_\ell\}_{\ell=0}^{T}$
\State \Return $A_{t+1:T}$
\end{algorithmic}
\end{algorithm}

\section{More Quantitative Results}
\label{supp:quantitative}
\begin{table}[t]
\centering
\resizebox{\columnwidth}{!}{%
\begin{tabular}{lcccccccc}
\toprule
Method
& RNN~\citep{abu2018will}
& I3D~\citep{carreira2017quo}
& ActionVLAD~\citep{girdhar2017actionvlad}
& Timeception~\citep{hussein2019timeception}
& VideoGraph~\citep{hussein2019videograph}
& EGO-TOPO~\citep{nagarajan2020ego}
& Anticipatr~\citep{nawhal2022rethinking}
& \textsc{IntenDiff} \\
\midrule
All mAP
& 32.6
& 32.7
& 29.8
& 35.6
& 22.5
& 38.0
& \textbf{39.1}
& 37.06 \\
\bottomrule
\end{tabular}}
\caption{Verb mAP comparison on EPIC-KITCHENS~\citep{Damen2021PAMI, damen2022rescaling, damen2018scaling}.}
\label{tab:epic-verb-map}
\end{table}
Table~\ref{tab:epic-verb-map} shows further SOTA comparison between \textsc{IntenDiff} with other anticipation methods on EPIC-KITCHENS-100~\citep{Damen2021PAMI, damen2022rescaling, damen2018scaling}. EPIC-KITCHENS is a large-scale egocentric dataset of unscripted and unedited daily activities recording using head-mounted cameras in 45 kitchens, 100 hours of footage, 700 long videos, 89,979 action segments, 97 verbs and 300 nouns~\citep{Damen2021PAMI, damen2022rescaling, damen2018scaling}. We follow the prior protocol~\citep{nawhal2022rethinking} for evaluation, where average precision is computed independently for each verb class across test videos, and the resulting class-wise AP values are averaged to obtain All mAP. The reported score is further averaged over the three observation ratios $K\in{25,50,75}$. As shown in Table~\ref{tab:epic-verb-map}, \textsc{IntenDiff} shows comparable result to current SOTA, even though verb mAP is less favorable to our design since it evaluates marginal class-confidence ranking rather than temporal or intention-level consistency across sampled futures.

\section{More Ablations}
\label{supp:ablations}
\begin{table}[t]
\centering
\renewcommand{\arraystretch}{1.2}
\scalebox{0.7}{
\begin{tabular}{@{}lcccccccc@{}}
\toprule
\multirow{2}{*}{Methods} & \multicolumn{4}{c}{$\beta$ $(\alpha=0.2)$} & \multicolumn{4}{c}{$\beta$ $(\alpha=0.3)$} \\
\cmidrule(lr){2-5} \cmidrule(lr){6-9}
& 0.1 & 0.2 & 0.3 & 0.5 & 0.1 & 0.2 & 0.3 & 0.5 \\
\midrule
 1-level & 30.77 & 25.21 & 23.73 & \textbf{21.64} & \textbf{32.93} & 28.67 & 23.48 & 25.44 \\
\cellcolor{Gray} 2-level & \textbf{33.41} & \textbf{35.09} & \textbf{24.13} & 19.35 & 32.64 & \textbf{28.77} & \textbf{24.15} & \textbf{26.58} \\
\bottomrule
\end{tabular}}
\caption{Ablation on the necessity of sub-intention diffusion. We compare direct VLM conditioning (\textit{1-level}) against the hierarchical design of \textsc{IntenDiff} (\textit{2-level}). The hierarchical design performs better in most settings, suggesting that stochastic sub-intention generation and uncertainty-aware conditioning improve robustness to noisy or hallucinated VLM signals. Default setting is highlighted in \textcolor{Gray}{color}. $\alpha$ denotes observation rate of the given video, and $\beta$ denotes prediction rate of the video.}
\label{tab:ablation_levels}
\end{table}
\noindent \textbf{Necessity of sub-intention diffusion module.}
We isolate and ablate the role of sub-intention diffusion module. Table~\ref{tab:ablation_levels} compares a variant using only direct VLM conditioning (\textit{1-level}) with the full two-level design of \textsc{IntenDiff} (\textit{2-level}). In the 1-level setting, VLM-derived semantics are injected directly into action diffusion, whereas the 2-level design first generates temporally evolving sub-intentions through Intention Diffusion and then conditions Action Diffusion on them. The 2-level design performs better in most settings, indicating that an intermediate sub-intention diffusion stage is beneficial beyond direct semantic conditioning alone. This suggests, even when VLM signals are hallucinated, the proposed sub-intention diffusion can stochastically sample multiple plausible sub-intentions, while uncertainty-aware conditioning reduces the influence of inconsistent ones.

\begin{table}[t]
\centering
\renewcommand{\arraystretch}{1.2}
\scalebox{0.7}{
\begin{tabular}{@{}lccc@{}}
\toprule
\textbf{Judge (AB/BA~\citep{kc2026babeljudge})} & \textbf{Accuracy (\%)} & \textbf{Consistency (\%)}& \textbf{Confidence (\%)} \\
\midrule
Gemma3 12B-IT~\citep{team2025gemma}     & 74.20 & 88.10 & 99.01 \\
InternVL2.5-2B~\citep{chen2024internvl}   & 74.75 & 64.80 & 88.76 \\
Idefics2-8B~\citep{laurenccon2024matters}      & 93.62 & 91.10 & 96.94 \\
\bottomrule
\end{tabular}}
\caption{Quantitative evaluation of generated sub-intentions using an LLM-as-a-judge protocol~\citep{zheng2023judging, shi2025judging, xu2024pride, wei2024systematic, qin2024large}. For each frame, the judge model compares the generated sub-intention against the human-annotated DARai L2 label~\citep{kaviani2025hierarchical} and decides which one better matches the visual evidence and describes the proper intention at the same moment. To control for positional bias, we evaluate every comparison in both candidate orders (AB and BA) following~\citep{kc2026babeljudge}, swapping the positions of the generated sub-intention and the human annotation. Accuracy denotes the proportion of cases in which the generated sub-intention is preferred, and Confidence denotes the average self-reported confidence of the judge. This is evaluated over 2,380 samples.}
\label{tab:llm_judge_subintention}
\end{table}


\begin{figure}[t]
\centering
\begin{tcolorbox}[
    width=0.9\linewidth,
    colback=gray!10,
    colframe=black!80,
    arc=5mm,
    boxrule=0.5pt,
    title={Prompt Design},
    colbacktitle=gray!25,
    coltitle=black,
    fonttitle=\bfseries\large,
    center title,
    left=4mm,
    right=4mm,
    top=3mm,
    bottom=3mm
]
\small\ttfamily
\texttt{You are a strict judge for intention (goal) descriptions conditioned on the image.}\\
\texttt{Compare candidate A vs candidate B for the SAME moment.}\\[0.3em]
\texttt{Rules:}\\
\texttt{1) Use only what is visually supported by the image. Do not invent details.}\\
\texttt{2) Prefer intention/goal statements over merely naming the action.}\\
\texttt{3) If both are equally good/bad or insufficient, output TIE.}\\
\texttt{Return JSON ONLY with keys: winner, confidence, rationale.}\\
\texttt{winner must be one of A, B, TIE. confidence must be in [0,1].}\\[0.5em]
\texttt{Action category: \{action\}}\\
\texttt{Time index: \{t\_idx\}}\\
\texttt{Candidate A: \{cand\_a\}}\\
\texttt{Candidate B: \{cand\_b\}}
\end{tcolorbox}
\caption{Prompt used for the LLM-as-a-judge evaluation~\citep{zheng2023judging, shi2025judging, xu2024pride, wei2024systematic, qin2024large}.}
\label{fig:llm_judge_prompt}
\end{figure}
\vspace{0.2cm}
\noindent \textbf{Quantitative evaluation of sub-intention.}
To assess whether the generated sub-intentions from \textsc{IntenDiff} provide more image-grounded intention descriptions than the human-annotated labels, we conduct an LLM-as-a-judge evaluation~\citep{zheng2023judging, shi2025judging, xu2024pride, wei2024systematic, qin2024large}. For each image-time pair, the judge model compares two candidate descriptions: the generated sub-intention and the corresponding DARai L2 label~\citep{kaviani2025hierarchical}. The judge is asked to decide which candidate better matches the visual evidence and illustrates proper intention for each frame. The exact prompt is illustrated in Figure~\ref{fig:llm_judge_prompt}. Table~\ref{tab:llm_judge_subintention} shows that the generated sub-intentions from \textsc{IntenDiff} are consistently preferred by multiple judge VLMs, suggesting that they more accurately capture the intention implied by the visual scene at the same moment.

\begin{figure}[ht!]
\centering
\includegraphics[width=\linewidth]{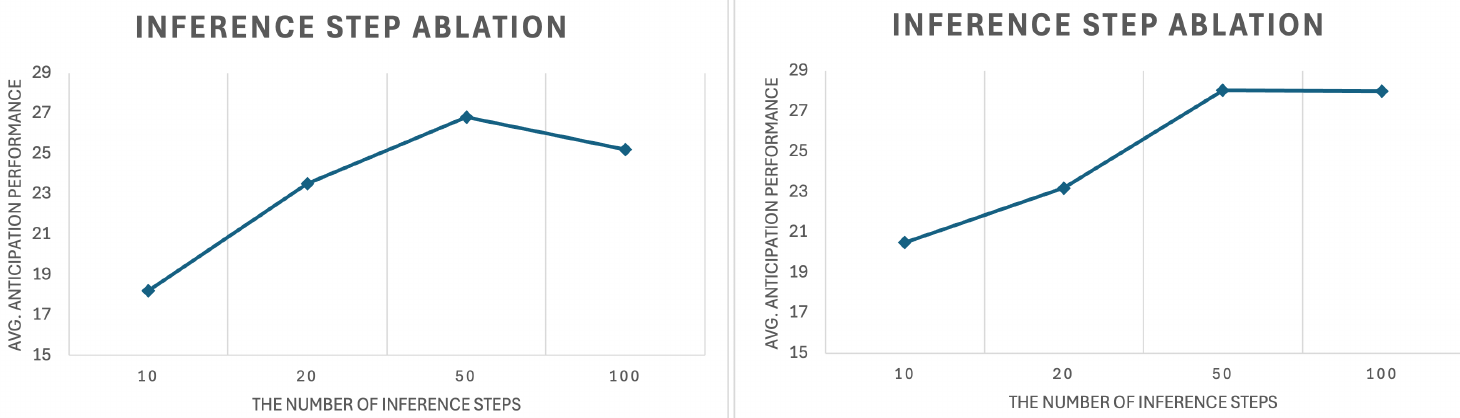}
\caption{Ablation on the number of diffusion inference steps at test time. The $x$-axis denotes the number of inference steps, and the $y$-axis denotes the average anticipation performance (\%). The left and right panels report results on DARai-\textit{fine-grained}~\citep{kaviani2025hierarchical} and DARai-\textit{coarse}~\citep{kaviani2025hierarchical}, respectively. Performance improves consistently up to 50 steps, whereas 100 steps brings marginal or negative gains. Based on this trade-off, we use 50 inference steps in the experiments.}
\label{fig:inference-step}
\end{figure}
\vspace{0.2cm}
\noindent \textbf{Inference step ablation study.}
In Figure~\ref{fig:inference-step}, we further examine the effect of the diffusion inference steps by varying the number of steps while keeping all other components fixed. Across a broad range (\eg, 10, 20, 50, 100 steps), we observe a peak at 50 steps, beyond which the gains slightly degrade. Based on this ablation, we fix the number of inference steps to 50 for all subsequent experiments, as it provides the best trade-off between anticipation performance and computational cost.

\begin{table}[t!]
\centering
\renewcommand{\arraystretch}{1.2}
\scalebox{0.6}{
\begin{tabular}{@{}lcccccccc@{}}
\toprule
\multirow{2}{*}{Methods} & \multicolumn{4}{c}{$\beta (\alpha=0.2)$} & \multicolumn{4}{c}{$\beta (\alpha=0.3)$} \\  
\cmidrule(lr){2-5} \cmidrule(lr){6-9} 
 &  0.1 & 0.2 & 0.3 & 0.5 & 0.1 & 0.2 & 0.3 & 0.5 \\  
\midrule
 Without positional encoding & 16.02 & 14.07 & 11.02 &  8.75 & 29.10 & 15.84 & 13.84 & 14.22 \\ 
 \midrule
 \cellcolor{Gray} \textbf{Positional encoding} & \textbf{33.41} & \textbf{35.09} & \textbf{24.13} & \textbf{19.35} & \textbf{32.64} & \textbf{28.77} & \textbf{24.15} & \textbf{26.58} \\  
\bottomrule
\end{tabular}}
\caption{This table shows the impact of positional encoding. Default setting is highlighted in \textcolor{Gray}{color}. $\alpha$ denotes observation rate of the given video, and $\beta$ denotes prediction rate of the video.}
\label{tab:positional-encoding}
\end{table}
\vspace{0.2cm}
\noindent \textbf{Impact of positional encoding.}
We ablate the role of positional encoding in our conditioning module by comparing variants with and without temporal position embeddings when attending to sub-intention tokens. As reported in Table~\ref{tab:positional-encoding}, imbuing temporal positions into the sub-intention sequence before causal attention yields substantial gains. This indicates that the model benefits from knowing when in the video each sub-intention hypothesis is expected to be relevant.

\begin{table}[t!]
\centering
\renewcommand{\arraystretch}{1.2}
\scalebox{0.6}{
\begin{tabular}{@{}lcccccccc@{}}
\toprule
\multirow{2}{*}{Methods} & \multicolumn{4}{c}{$\beta (\alpha=0.2)$} & \multicolumn{4}{c}{$\beta (\alpha=0.3)$} \\  
\cmidrule(lr){2-5} \cmidrule(lr){6-9} 
 &  0.1 & 0.2 & 0.3 & 0.5 & 0.1 & 0.2 & 0.3 & 0.5 \\  
\midrule
Inference $G$ & 26.44 & 23.28 & 23.37 & 23.03 & 37.59 & 34.78 & 31.09 & 27.38 \\
 \midrule
 \cellcolor{Gray} \textbf{Ground-truth $G$} & \textbf{27.40} & \textbf{25.38} & \textbf{25.90} & \textbf{25.92} & \textbf{39.80} & \textbf{36.48} & \textbf{32.52} & \textbf{28.78} \\ 
\bottomrule
\end{tabular}}
\caption{\textbf{Effect of the source of global intention $G$ on Breakfast.} Our main experiments use the dataset-provided ground-truth $G$. Here, we instead infer $G$ from the observed action using a Naive Bayes classifier trained on the training split, and provide the inferred $G$ to \textsc{IntenDiff}. $\alpha$ denotes observation rate of the given video, and $\beta$ denotes prediction rate of the video.}
\label{tab:G_inference}
\end{table}
\vspace{0.2cm}
\noindent \textbf{Effect of the source of global intention $G$.}
Throughout the main experiments, we use the dataset-provided ground truth global intention $G$. Table~\ref{tab:G_inference} investigate whether $G$ can instead be inferred from the observed action history. For each of the four official Breakfast dataset splits, we truncate each video at the observation boundary $\alpha $ and represent the ground-truth action labels within the observed prefix as a 48-dimensional binary action-presence vector $\mathbf{x}_{\mathrm{obs}}$. We then train a Naive Bayes classifier using training splits to estimate $p(G\mid\mathbf{x}_{\mathrm{obs}})$ and predict $\hat{G}=\arg\max_G p(G\mid\mathbf{x}_{\mathrm{obs}})$ on the corresponding test partition. The classifier recovers $G$ with 85.75\% and 92.87\% accuracy at $\alpha=0.2$ and $0.3$, respectively. Table~\ref{tab:G_inference} shows $\hat{G}$ achieves comparable MoC compared to that of ground-truth $G$, with only $1.90$ MoC difference.

\section{More Qualitative Results}
\label{supp:qualitative}
\begin{figure}[ht!]
\centering
\includegraphics[width=\linewidth]{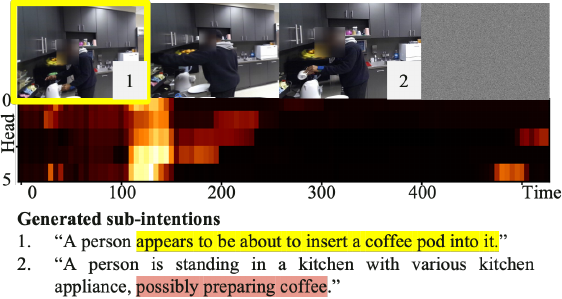}
   \caption{This figure visualizes the attention map when conditioning the next action on sub-intentions under the same global intention `making coffee'. (1) The model produces a specific and fine-grained sub-intention (``insert a coffee pod'') which leads to a concentrated attention map. (2) When the generated sub-intention undergoes semantic drift toward a coarser and less action-grounded intention (``possibly preparing coffee''), the attention becomes more diffuse.}
\label{fig:uncertainty-attention}
\end{figure}

\begin{figure}[ht!]
\centering
\includegraphics[width=\linewidth]{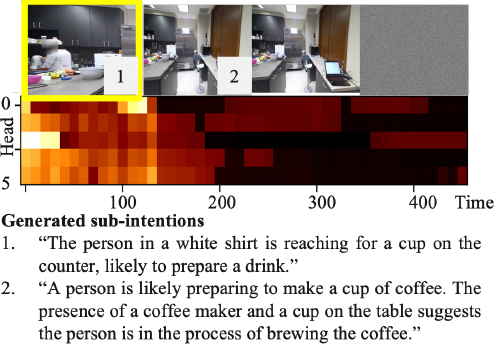}
   \caption{This figure visualizes the attention map when predicting the next action conditioned on sub-intentions. (1) When the model generates a specific, fine-grained sub-intention (``The person in a white shirt is reaching for a cup on the counter, likely to prepare a drink''), the corresponding attention is strong and concentrated. (2) Under limited camera FOV (field-of-view), missing object cues cause the sub-intentions to drift to a coarser and more generic one (``Likely preparing to make a cup of coffee, by the presence of a coffee maker''), resulting in weaker and more scattered attention weights.  }
\label{fig:more-attention}
\end{figure}

\begin{figure*}[ht!]
\centering
\includegraphics[width=\linewidth]{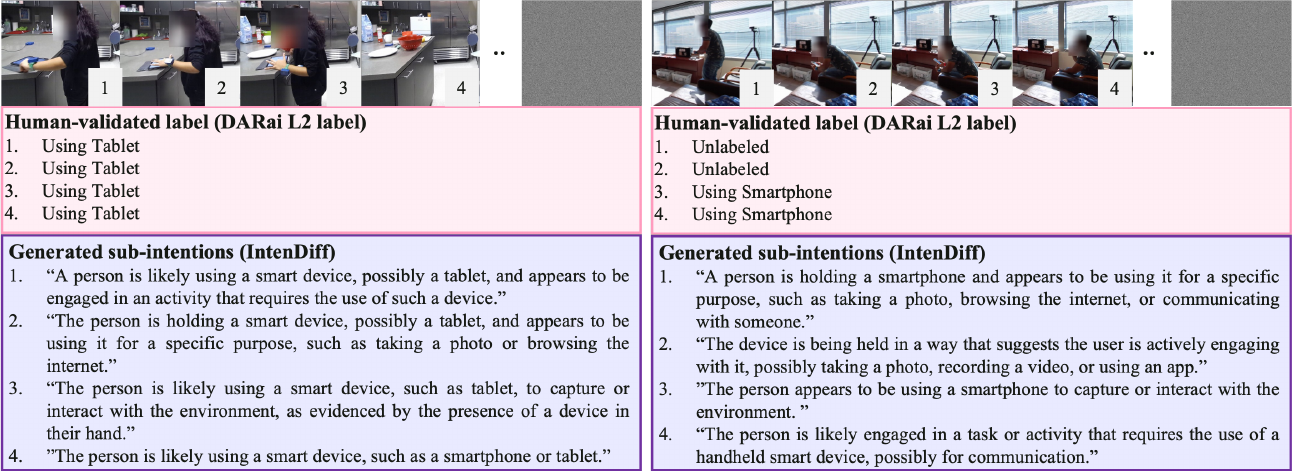}
   \caption{This figure compares our generated sub-intentions (purple) with the human-validated labels (pink). Each number (1-4) corresponds to each frame index. While the human-validated label are coarse, repeated, and occasionally missing for certain frames, our sub-intentions capture finer-grained intentions that are not directly observable in the frames themselves.}
\label{fig:human-label-comparison}
\end{figure*}

\begin{figure*}[ht!]
\centering
\includegraphics[width=\linewidth]{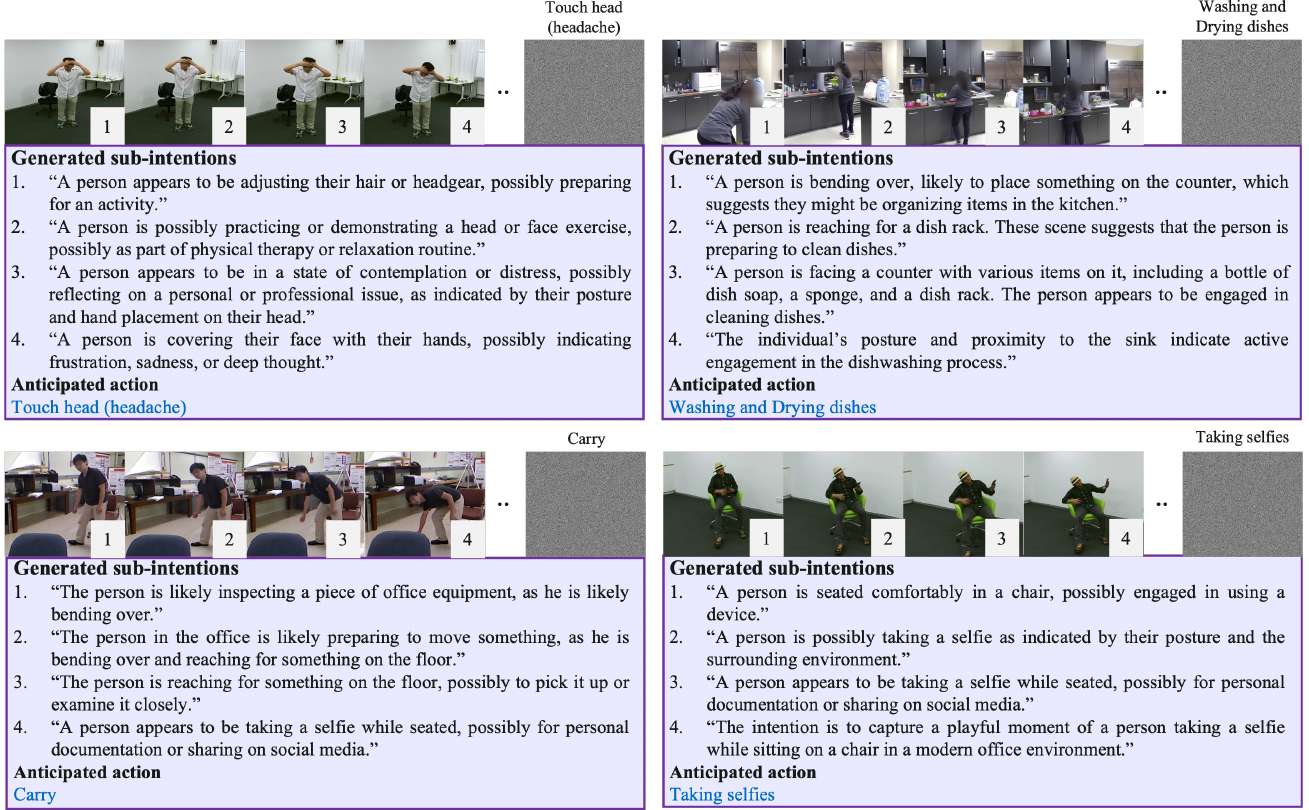}
   \caption{This figure illustrates the qualitative results of \textsc{IntenDiff}. Our generated sub-intentions correctly capture hidden intentions that are sometimes cannot be directly inferred from the observed frames. Each number (1-4) corresponds to each frame index.}
\label{fig:more-qualitative}
\end{figure*}

\begin{figure*}[ht!]
\centering
\includegraphics[width=\linewidth]{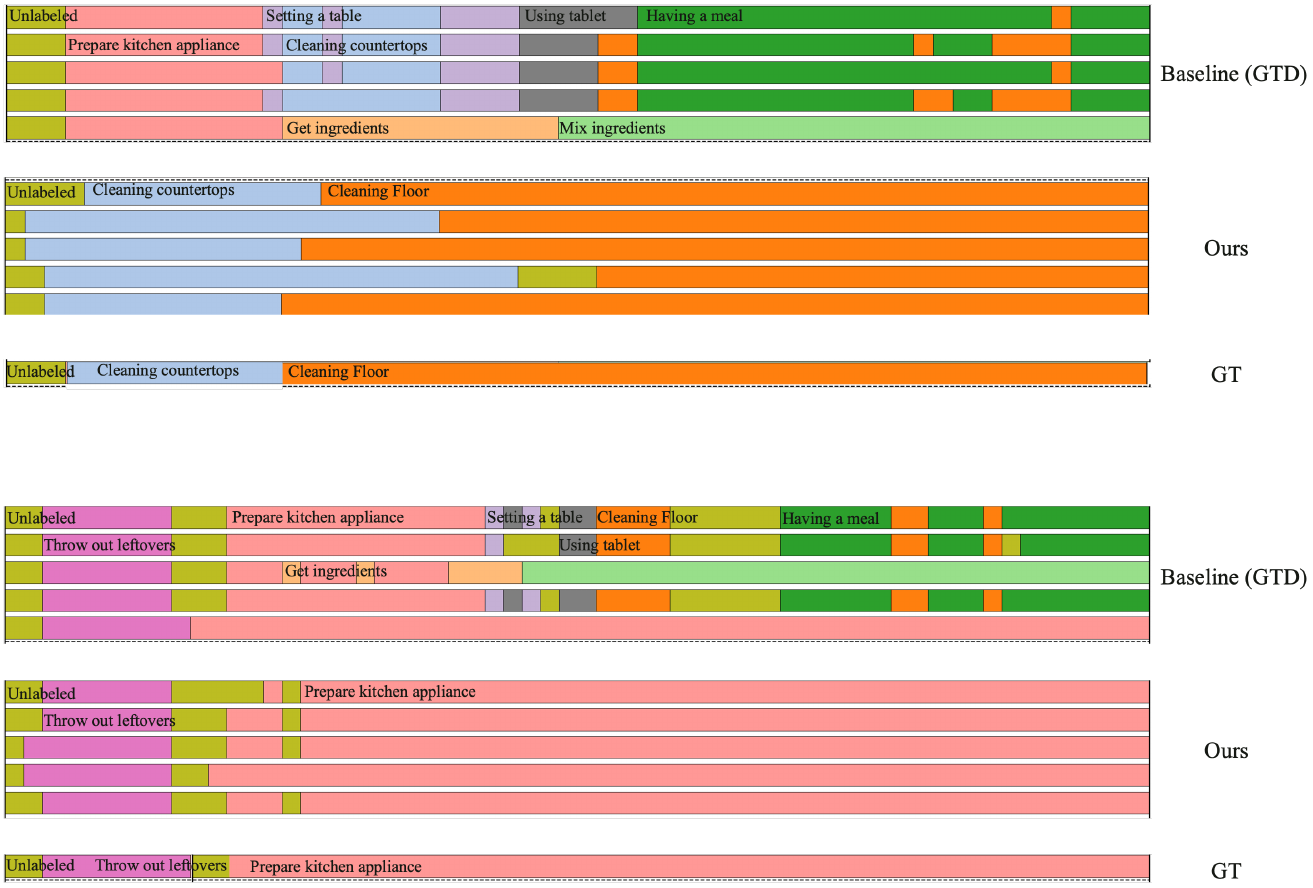}
   \caption{This figure compares sampled action labels from the baseline method~\citep{zatsarynna2024gated} and \textsc{IntenDiff}. Across all samples, \textsc{IntenDiff} consistently recovers the ground truth actions, whereas the baseline exhibits high uncertainty and produces diverse labels that are not aligned with the video's overall global intention. Best viewed in color.}
\label{fig:qualitative-end-result}
\end{figure*}

We plot visualization results of the attention map in Figure~\ref{fig:uncertainty-attention} and Figure~\ref{fig:more-attention}, comparison with human-validated label in Figure~\ref{fig:human-label-comparison} and more qualitative results in Figure~\ref{fig:more-qualitative}. We also provide qualitative results of our predictions over baseline model~\citep{zatsarynna2024gated} in Figure~\ref{fig:qualitative-end-result}.


\section{Derivation of Definition 1}
\label{supp:pf_definition_1}
This section illustrates how $\mathcal{L}_{\mathrm{vlm}}$ instantiates $\mathcal{S}_G$. \textbf{\textit{Definition 1}} introduces $\mathcal{S}_G$ as the intention-consistent semantic space associated with the observed video $\bm{F}$ and global intention $G$. $\mathcal{S}_G$ can be interpreted as a collection of local semantic subspace around VLM anchors $\{\mu_\ell\}_{\ell=0}^{T}$. Concretely, the per-time-step term of Eq.~\eqref{eq:l_vlm} is

\begin{equation}
\begin{aligned}
&-\log
\frac{\exp(\cos(\hat I_\ell,\mu_\ell)/\kappa)}
{\sum_{u=0}^{T}\exp(\cos(\hat I_\ell,\mu_u)/\kappa)} \\
&\quad=
\log\!\left[
1+\sum_{u\neq \ell}
\exp\!\left(
\frac{\cos(\hat I_\ell,\mu_u)-\cos(\hat I_\ell,\mu_\ell)}{\kappa}
\right)
\right].
\end{aligned}
\label{eq:app_lstep}
\end{equation}

Minimizing Eq.~\eqref{eq:app_lstep} encourages
\begin{equation}
\cos(\hat I_\ell,\mu_\ell)
>
\cos(\hat I_\ell,\mu_u),
\qquad
u\neq \ell,
\label{eq:app_align_sep}
\end{equation}
thereby aligning the sub-intention $\hat I_\ell$ to its matched anchor $\mu_\ell$ while separating it from anchors at other time steps. For stochastic samples $\{\hat I_\ell^{(s)}\}_{s=1}^{S}$, we define anchor-centered residuals $r_\ell^{(s)}=\hat I_\ell^{(s)}-\mu_\ell$, as in \textbf{\textit{Definition 2}}, so that each sample is written as $\hat I_\ell^{(s)}=\mu_\ell+r_\ell^{(s)}$. Hence, $\{\hat I_\ell^{(s)}\}_{s=1}^{S}$ can be viewed as a local anchor-centered semantic subspace around $\mu_\ell$. Let
\begin{equation}
R_\ell
=
\big[
r_\ell^{(1)},\dots,r_\ell^{(S)}
\big]
\in\mathbb{R}^{D\times S},
\label{lab:matrix-pi-l}
\end{equation}
and let $\Pi_\ell\in\mathbb{R}^{D\times m}$ be the matrix of the top-$m$ left singular vectors of $R_\ell$. Then $\mathrm{span}(\Pi_\ell)$ provides an empirical approximation of the local intention-consistent directions around $\mu_\ell$~\citep{zhang2004principal,tyagi2013tangent,zhang2011improved,zhan2011robust}. Therefore, $\mathcal{S}_G$ is instantiated by local anchor-centered sample subspaces, whose dominant directions are approximated by $\mathrm{span}(\Pi_\ell)$:
\begin{equation}
\mathcal{S}_G
\;\approx\;
\bigcup_{\ell=0}^{T}
\left\{
\hat I_\ell^{(s)}
\right\}_{s=1}^{S},
\mathrm{span}(\Pi_\ell)\approx \mathrm{span}\!\left(
\left\{
\hat I_\ell^{(s)}-\mu_\ell
\right\}_{s=1}^{S}
\right).
\label{eq:app_sg_union}
\end{equation}

\section{Derivation of Definition 2}
\label{supp:pf_definition_2}
Following ~\citep{zhang2004principal,tyagi2013tangent,zhang2011improved,zhan2011robust}, \textbf{\textit{Definition 2}} uses a tangent subspace basis $\Pi_\ell$ to quantify intention-consistent variation around $\mu_\ell$. Since the latent intention space is not directly observable, we estimate $\Pi_\ell$ empirically from the residual matrix $R_\ell=[r_\ell^{(1)},\dots,r_\ell^{(S)}]$ (Eq.~\eqref{lab:matrix-pi-l}). This estimate is based on a finite set of stochastic samples, so we aim to capture the dominant local variation directions around the anchor $\mu_\ell$ through a stable low-rank approximation~\citep{zhang2004principal,tyagi2013tangent,zhang2011improved,zhan2011robust}. Specifically, we compute a truncated SVD~\citep{zhang2004principal,tyagi2013tangent,zhang2011improved,zhan2011robust} of $R_\ell$, where $\Pi_\ell\in\mathbb{R}^{D\times m_\ell}$ contains the first $m_\ell$ left singular vectors of $R_\ell$. In our implementation, we use a fixed rank $m_{\max}=16$ and set $m_\ell=\min(S,m_{\max})$. This keeps the estimated tangent dimension $m_\ell$ from exceeding the information supported by the sampled residual matrix $S$. Algorithm~\ref{alg:emp_tangent} summarizes this estimator.

\begin{algorithm}[ht!]
\caption{Empirical tangent estimation for Definition~2}
\label{alg:emp_tangent}
\small
\begin{algorithmic}[1]
\Require VLM anchor $\mu_\ell\in\mathbb{R}^D$, stochastic samples $\{\hat I_\ell^{(s)}\}_{s=1}^{S}$, fixed rank $m_{\max}$
\Ensure Empirical tangent basis $\Pi_\ell\in\mathbb{R}^{D\times m_\ell}$ and selected rank $m_\ell$

\For{$s=1,\dots,S$}
    \State $r_\ell^{(s)} \gets \hat I_\ell^{(s)} - \mu_\ell$
\EndFor
\State $R_\ell \gets [r_\ell^{(1)},\dots,r_\ell^{(S)}] \in \mathbb{R}^{D\times S}$
\State Compute $R_\ell = U_\ell \Sigma_\ell V_\ell^\top$
\State $m_\ell \gets \min(S,\,m_{\max})$
\State $\Pi_\ell \gets U_\ell[:,1:m_\ell]$
\State \Return $\Pi_\ell,\; m_\ell$
\end{algorithmic}
\end{algorithm}

\section{Derivation of Eq.~\eqref{eq:dispersion_scaling}}
\label{supp:pf_eq_7}
This section provides a step-by-step derivation and interpretation of Eq.~\eqref{eq:dispersion_scaling}. Given the conditioning token
$m_\ell^{(s)} = \gamma\mu_\ell + (1-\gamma)\hat{I}_\ell^{(s)}$ with $\gamma\in[0,1]$,
we derive $\mathcal{U}_\ell^m := \mathbb{E}_s\!\left[\|\Pi_\ell \Pi_\ell^\top(m_\ell^{(s)}-\mu_\ell)\|_2^2\right]
= (1-\gamma)^2\,\mathcal{U}_\ell$ as follows. Substituting the definition of $m_\ell^{(s)}$ gives
\begin{align}
  m_\ell^{(s)} - \mu_\ell
  &= \gamma\mu_\ell + (1-\gamma)\hat{I}_\ell^{(s)} - \mu_\ell \notag\\
  &= (1-\gamma)\!\left(\hat{I}_\ell^{(s)} - \mu_\ell\right)
   = (1-\gamma)\,r_\ell^{(s)}.
  \label{eq:residual}
\end{align}

Since $m_\ell^{(s)}-\mu_\ell=(1-\gamma)r_\ell^{(s)}$, the conditioning-token residual is only a scalar rescaling of the original residual. Therefore, for any fixed $\gamma\neq 1$, the sample sets $\{m_\ell^{(s)}-\mu_\ell\}_{s=1}^S$ and $\{r_\ell^{(s)}\}_{s=1}^S$ span the same local subspace around $\mu_\ell$. Hence, the tangent basis $\Pi_\ell$ estimated from $R_\ell=[r_\ell^{(1)},\dots,r_\ell^{(S)}]$ can be also used unchanged when measuring the tangential dispersion of the conditioning tokens. Applying the projector $\Pi_\ell \Pi_\ell^\top$ to both sides of Eq.~\eqref{eq:residual}, we obtain
\begin{equation}
  \Pi_\ell \Pi_\ell^\top\!\left(m_\ell^{(s)}-\mu_\ell\right)
  = (1-\gamma)\,\Pi_\ell \Pi_\ell^\top r_\ell^{(s)}.
  \label{eq:linear}
\end{equation}

Taking squared $\ell_2$ norms gives
\begin{equation}
  \left\|\Pi_\ell \Pi_\ell^\top\!\left(m_\ell^{(s)}-\mu_\ell\right)\right\|_2^2
  = (1-\gamma)^2\,\|\Pi_\ell \Pi_\ell^\top r_\ell^{(s)}\|_2^2.
  \label{eq:homo}
\end{equation}

Taking expectation over $s$ yields

\begin{equation}
\begin{aligned}
  \mathcal{U}_\ell^m
  &= \mathbb{E}_s\!\left[(1-\gamma)^2\|\Pi_\ell \Pi_\ell^\top r_\ell^{(s)}\|_2^2\right] \\
  &= (1-\gamma)^2\,\mathbb{E}_s\!\left[\|\Pi_\ell \Pi_\ell^\top r_\ell^{(s)}\|_2^2\right] \\
  &= (1-\gamma)^2\,\mathcal{U}_\ell.
\end{aligned}
\label{eq:eq7_derived}
\end{equation}

In particular, $\gamma=0$ recovers the full uncertainty $\mathcal{U}_\ell^m=\mathcal{U}_\ell$, while $\gamma=1$ collapses all conditioning tokens to the anchor $\mu_\ell$, giving $\mathcal{U}_\ell^m=0$. Thus, Eq.~\eqref{eq:eq7_derived} shows that the intention-level uncertainty transmitted to Action Diffusion is scaled by $(1-\gamma)^2$. Because $\gamma$ is learnable, the model autonomously determines how much uncertainty to inject into the conditioning tokens $m_\ell^{(s)}$. This is consistent with the positive Pearson correlations shown in Table~\ref{tab:alpha_perf}, which show that larger within-$\mathcal{S}_G$ variance among sub-intention samples is associated with higher learned $\gamma$, suggesting that $\gamma$ co-varies with realized intention-level variability.

Additionally, we evaluate the realized intention-level variability (Eq.~\eqref{eq:dispersion_scaling}) independently of the representation learned by \textsc{IntenDiff}. For each Breakfast test instance, we use its annotated observed actions to retrieve training videos with the same recent action sequence. We then measure how diverse their subsequent actions and global goals are, yielding the model-independent ambiguity measures $H_{\mathrm{next}}$ and $H_{\mathrm{goal}}$, respectively. Here, $H_{\mathrm{next}}$ is the entropy of the next-action distribution, and $H_{\mathrm{goal}}$ is the entropy of the global-goal distribution. 

We then directly compare the realized variability from Eq.~\eqref{eq:dispersion_scaling} with both external ambiguity measures. For global-goal ambiguity (Table~\ref{tab:hgoal_external_validity}), Spearman's $\rho$ is positive in all eight $(\alpha,\beta)$ settings, with an average of 0.357. Moreover, all AUSE/random ratios are below 1, indicating that Eq.~\eqref{eq:dispersion_scaling} variability identifies instances with high $H_{\mathrm{goal}}$ more effectively than random selection. The same pattern holds for next-action ambiguity (Table~\ref{tab:hnext_external_validity}). Spearman's $\rho$ remains positive in every setting, while AUSE/random is consistently below 1. Therefore, instances that are independently identified as more ambiguous from their ground-truth continuation statistics also exhibit greater realized intention-level variability under \textsc{IntenDiff}.

\begin{table}[t]
\centering
\small
\resizebox{\columnwidth}{!}{%
\begin{tabular}{lrrrrrrrr}
\toprule
& \multicolumn{4}{c}{$\beta (\alpha=0.2)$}
& \multicolumn{4}{c}{$\beta (\alpha=0.3)$} \\
\cmidrule(lr){2-9}
& $0.1$ & $0.2$ & $0.3$ & $0.5$
& $0.1$ & $0.2$ & $0.3$ & $0.5$ \\
\midrule
Spearman $\rho$
& 0.199 & 0.172 & 0.262 & 0.258
& 0.446 & 0.505 & 0.582 & 0.428 \\
AUSE/random
& 0.851 & 0.918 & 0.756 & 0.680
& 0.589 & 0.567 & 0.448 & 0.566 \\
\bottomrule
\end{tabular}}
\caption{\textbf{External validation of realized intention-level variability.}
We compare the variability realized by Eq.~\eqref{eq:dispersion_scaling} with independently measured
goal ambiguity $H_{\mathrm{goal}}$ on Breakfast. $H_{\mathrm{goal}}$ is
computed from the global-goal labels of training videos sharing the observed
ground-truth action prefix, independently of \textsc{IntenDiff}'s
representation and learning objective. Spearman's $\rho$ measures their rank
correlation, while AUSE/random evaluates the variability-induced ranking
against the oracle $H_{\mathrm{goal}}$ ranking. Higher $\rho$ and
AUSE/random below 1 indicate stronger agreement.}
\label{tab:hgoal_external_validity}
\end{table}

\begin{table}[t]
\centering
\small
\resizebox{\columnwidth}{!}{%
\begin{tabular}{lrrrrrrrr}
\toprule
& \multicolumn{4}{c}{$\beta (\alpha=0.2)$}
& \multicolumn{4}{c}{$\beta (\alpha=0.3)$} \\
\cmidrule(lr){2-9}
& $0.1$ & $0.2$ & $0.3$ & $0.5$
& $0.1$ & $0.2$ & $0.3$ & $0.5$ \\
\midrule
Spearman $\rho$
& 0.260 & 0.212 & 0.202 & 0.139
& 0.475 & 0.435 & 0.543 & 0.365 \\
AUSE/random
& 0.843 & 0.920 & 0.852 & 0.858
& 0.498 & 0.631 & 0.574 & 0.656 \\
\bottomrule
\end{tabular}}
\caption{\textbf{External validation of realized intention-level variability.}
We compare the variability realized by Eq.~\eqref{eq:dispersion_scaling} with independently measured
next-action ambiguity $H_{\mathrm{next}}$ on Breakfast. $H_{\mathrm{next}}$
is computed from the entropy of next-action labels among training videos
sharing the observed ground-truth action prefix, independently of
\textsc{IntenDiff}'s representation and learning objective. Spearman's $\rho$
measures their rank correlation, while AUSE/random evaluates the
variability-induced ranking against the oracle $H_{\mathrm{next}}$ ranking.
Higher $\rho$ and AUSE/random below 1 indicate stronger agreement with
externally defined next-action ambiguity.}
\label{tab:hnext_external_validity}
\end{table}

\section{Analysis of Eq.~\eqref{eq:intention_inconsistent}}
\label{supp:pf_eq_9}
From Eq.~\eqref{eq:cond_token_m}, we get $m_\ell^{(s)}-\mu_\ell=(1-\gamma)r_\ell^{(s)}$, where the anchor-conditioned residuals are scalar-rescaled. So, for any fixed $\gamma$, $m_\ell^{(s)}$ spans the same local subspace as $r_\ell^{(s)}$. Therefore, we can use the same empirical basis $\Pi_\ell$ estimated from $\{r_\ell^{(s)}\}_{s=1}^S$ for both the tangential (Section~\ref{supp:pf_eq_7}) and normal decomposition (Section~\ref{supp:pf_eq_9}) of $m_\ell^{(s)}-\mu_\ell$. Since $\Pi_\ell$ has orthonormal columns, $\Pi_\ell\Pi_\ell^\top$ is the orthogonal projector onto the estimated local tangent subspace, and $\mathbf{I}-\Pi_\ell\Pi_\ell^\top$ projects onto its orthogonal complement. Accordingly, $\Pi_\ell\Pi_\ell^\top(m_\ell^{(s)}-\mu_\ell)$ captures variation explained by the local anchor-centered semantic subspace (Section~\ref{supp:pf_eq_7}), whereas $(\mathbf{I}-\Pi_\ell\Pi_\ell^\top)(m_\ell^{(s)}-\mu_\ell)$ indicates how much the conditioning token $m_\ell^{(s)}$ deviates from the locally supported semantic subspace. Under this local geometric approximation, $(\mathbf{I}-\Pi_\ell\Pi_\ell^\top)(m_\ell^{(s)}-\mu_\ell)$ serves as a proxy for intention-inconsistent drift.

Table~\ref{tab:correlation} shows that the normal component in Eq.~\eqref{eq:intention_inconsistent} is negatively correlated with the magnitude of uncertainty-aware attention weights across datasets. This indicates that the model tends to assign lower attention to conditioning tokens $m_\ell^{(s)}$ that deviate from the local intention-consistent semantic space, supporting consistency between this geometric approximation and the learned attention behavior.

\section{Discussion}
\label{supp:discussion}
\noindent \textbf{Limitations and future work.}
While \textsc{IntenDiff} explicitly models intention-level uncertainty via sub-intention diffusion and uncertainty-aware conditioning, it still has several limitations. First, on Breakfast at $\beta=0.5, \alpha=0.3$, as depicted in Table~\ref{tab:main-experiment}, \textsc{IntenDiff}'s Top-1 MoC (42.51) falls below GTD (46.89). We attribute this to Breakfast's relatively short average video duration, where the long-horizon prediction window $\beta=0.5$ extends beyond the video's natural intention boundary, diminishing the advantage of intention-level modeling. This is consistent with \textsc{IntenDiff}'s larger gains on DARai, which features longer untrimmed videos. Second, the current formulation assumes access to a reasonably informative global intention at training time on procedural datasets, and relies on a generic template (“a person is going to perform an activity”) on atomic-action datasets. Although this generic template shows improved performance with large margin, this may limit performance when the text prior is misaligned with the visual content~\citep{kim2026information} or culturally biased. Third, the hierarchical two-stage diffusion with a large VLM backbone and CLIP text encoder incurs non-trivial computational and memory costs, which may hinder deployment in real-time or resource-constrained settings. Lastly, sub-intentions are learned in a label-free manner and evaluated indirectly through downstream anticipation performance and correlation statistics, rather than through human-annotated intention labels; as a result, semantic faithfulness of the generated sub-intentions is not fully guaranteed.
To counter these limitations, first, we can jointly infer global intentions and sub-intentions from video, rather than treating the global intention as given. Second, designing lighter-weight or distillation-based model would make hierarchical intention diffusion more practical for real-time applications. Finally, releasing and standardizing benchmarks with human-validated intention or sub-intention annotations would allow more direct evaluation of intention modeling and uncertainty calibration.

\vspace{0.2cm}
\noindent \textbf{Broader impact.}
By shifting uncertainty modeling from purely observation-level variability to time-evolving intentions, \textsc{IntenDiff} offers more interpretable and cautious long-horizon predictions that could benefit safety-critical applications such as assistive robotics or driver assistance, where understanding ``why" an action occurs is as important as predicting ``what" comes next. We hope that framing intention modeling as an explicit, uncertainty-aware and language-grounded process encourages more transparent, accountable anticipation systems rather than opaque black-box systems.

\begin{table*}[ht!]
\centering
\small
\renewcommand{\arraystretch}{1.3}
\setlength{\tabcolsep}{5pt}
\begin{tabular}{p{5.5cm} p{9.5cm}}
\toprule
\textbf{Symbol} & \textbf{Meaning} \\
\midrule

$A_{t+1:T}$ 
& Future action sequence to be anticipated. \\

$A_{t+1:T}^{(\tau)}$ 
& Noisy action representation at diffusion step $\tau$. \\

$\alpha$ 
& Observation rate of video. \\

$\beta$ 
& Prediction rate of video. \\

$\beta_\tau$ 
& Diffusion noise variance at action diffusion step $\tau$. \\

$\mathrm{CATT}(\cdot)$ 
& Causal attention module for uncertainty-aware conditioning. \\

$D$ 
& Latent feature dimension of the aligned semantic space. \\

$D_\phi$ 
& Reverse denoiser for Action Diffusion. \\

$\bm{F}$ 
& Partially observed video frames up to observation time $t$. \\

$G$ 
& Global intention of the video. \\

$g_I, g_T$ 
& Learnable projection heads for sub-intention features and VLM features, respectively. \\

$I_{0:T}$ 
& Temporally evolving latent sub-intention sequence. \\

$I_{0:T}^{(\tau)}$ 
& Denoised sub-intention sequence at diffusion step $\tau$. \\

$\hat{I}_\ell$ 
& Normalized projected sub-intention representation at time $\ell$. \\

$\hat{I}_\ell^{(s)}$ 
& The $s$-th normalized sub-intention sample at time $\ell$. \\

$\ell$ 
& Video time-step index. \\

$\mathcal{L} = \mathcal{L}_{\text{intent}} + \lambda_{\text{act}}\mathcal{L}_{\text{act}}$ 
& Overall training objective. \\

$\mathcal{L}_{\text{act}}$ 
& Denoising loss for Action Diffusion. \\

$\mathcal{L}_{\text{global}}$ 
& Global-intention consistency loss that aligns $I_{0:T}$ with $G$. \\

$\mathcal{L}_{\text{vlm}}$ 
& Contrastive VLM alignment loss that aligns $\hat I_\ell$ with $\mu_\ell$. \\

$\bar m_\ell=\mathrm{MLP}(\{m_\ell^{(s)}\}_{s=1}^S)$ 
& Aggregated conditioning token to modulate Action Diffusion. \\

$m_\ell$ 
& Estimated tangent subspace dimension used at time $\ell$. \\

$m_\ell^{(s)}=\gamma \mu_\ell + (1-\gamma)\hat I_\ell^{(s)}$ 
& Conditioning token formed with $\mu_\ell$ and aligned $\hat I_\ell^{(s)}$. \\

$m_{\max}$ 
& Fixed rank (fixed to 16) for truncated SVD. \\

$(m_\ell^{(s)}-\mu_\ell)_{\perp}$ 
& Intention-inconsistent drift outside $\mathcal{S}_G$. \\

$\Pi_\ell$ 
& Empirical tangent subspace basis at time $\ell$, given by the top left singular vectors of $R_\ell$. \\

$p(A_{t+1:T}\mid \bm{F},G)$ 
& Target conditional distribution of future actions given $\bm{F}, G$. \\

$p(I_{0:T}\mid \bm{F},G)$ 
& Intention Diffusion distribution that generates plausible $I_{0:T}$. \\

$R_\ell=[r_\ell^{(1)},\dots,r_\ell^{(S)}]$ 
& Residual matrix to estimate $\mathcal{S}_G$ around $\mu_\ell$. \\

$r_\ell^{(s)}=\hat I_\ell^{(s)}-\mu_\ell$ 
& Anchor-centered residual of the $s$-th sample at time $\ell$. \\

$r_{\ell,\parallel}^{(s)}=\Pi_\ell \Pi_\ell^\top r_\ell^{(s)}$ 
& Intention-consistent variation within the local semantic space. \\

$S$ 
& Number of stochastic sub-intention samples at each time step. \\

$\mathcal{S}_G \subset \mathbb{R}^D$ 
& Intention-consistent semantic space associated with $\bm{F}$ and $G$. \\

$T_d$ 
& Total number of diffusion steps in Intention Diffusion. \\

$(\tau)$ 
& Diffusion step index. \\

$\kappa$
& Temperature parameter in the contrastive alignment loss. \\

$\mu_\ell$ 
& Normalized VLM anchor at time $\ell$. \\

$\mathcal{U}_\ell
= \mathbb{E}_s[\|r_{\ell,\parallel}^{(s)}\|_2^2]$ 
& Intention-level uncertainty at time $\ell$. \\

$\mathcal{U}_\ell^m$ 
& Realized intention-level uncertainty. \\

$\gamma\in[0,1]$ 
& Learnable parameter controlling the anchoring toward $\mu_\ell$. \\

\bottomrule
\end{tabular}
\caption{Notation for \textsc{IntenDiff}.}
\label{tab:notation_summary}
\end{table*}

\end{document}